\documentclass{article}
\usepackage[T1]{fontenc}
\usepackage{amsmath,amssymb,amsthm,booktabs,graphicx}
\usepackage{hyperref}

\usepackage{algorithm}
\usepackage{algorithmic}
\usepackage{float}
\usepackage[preprint]{icml2027}
\usepackage{array}

\newcommand{\tc}{AskTwice}
\newcommand{\Corr}{\operatorname{Corr}}
\newcommand{\Var}{\operatorname{Var}}
\newcommand{\Cov}{\operatorname{Cov}}
\newcommand{\clip}{\operatorname{clip}}
\newtheorem{proposition}{Proposition}
\newcommand{\ci}[2]{[#1,\,#2]}

\icmltitlerunning{Ask Twice: Turning a Frozen Quantile Forecaster into a Path Generator}
\icmlkeywords{probabilistic forecasting, time series, foundation models, copulas, sample paths}

\begin{document}
\raggedbottom
\icmltitlerunning{Ask Twice: Turning a Frozen Quantile Forecaster into a Path Generator}
\twocolumn[
\thispagestyle{plain}
\begin{center}
{\large\bf Ask Twice: Turning a Frozen Quantile Forecaster into a Path Generator\par}
\vskip 0.22in
\begin{tabular}{@{}>{\centering\arraybackslash}p{2.7in}@{\hspace{0.3in}}>{\centering\arraybackslash}p{2.7in}@{}}
{\normalsize Vladimir Poludnyakov} & {\normalsize Alexey Zaytsev}\\
{\small\begin{tabular}[t]{@{}c@{}}Applied AI Institute\\ Moscow Independent Research and Technology\\ Institute of Artificial Intelligence\\ Moscow, Russia\\ poludnakovvladimir@gmail.com\end{tabular}} &
{\small\begin{tabular}[t]{@{}c@{}}Applied AI Institute\\ Risk AI Research Lab\\ Moscow, Russia\\ likzet@gmail.com\end{tabular}}
\end{tabular}
\end{center}
\vskip 0.25in
]
\hypersetup{pdftitle={Ask Twice: Turning a Frozen Quantile Forecaster into a Path Generator},pdfsubject={},pdfauthor={Vladimir Poludnyakov, Alexey Zaytsev},pdfkeywords={probabilistic forecasting, time series, foundation models, copulas, sample paths}}
\makeatletter\global\icml@noticeprintedtrue\makeatother

\begin{abstract}
Time-series foundation models forecast each future step separately, as a set of quantiles, but many decisions depend on the whole path: whether a peak crosses a limit or when it comes. Training-free methods couple the steps with a dependence estimated from the history, which ignores what the model expects for the coming horizon. We propose \tc, a training-free adapter that queries the frozen model twice, on the series and on its first differences. If two neighboring steps are each uncertain but their difference is not, they must move together, so the two forecasts give a target correlation for every pair of neighboring steps; the sampler keeps the forecast marginals and costs one extra forward pass. On targets observed after the release of every model we use (32 sources) and with 96 observations of history, \tc{} lowers the CRPS of the path maximum by 30\% against the historical AR(1) copula, and by 15.5\% against the same sampler fed with the historical correlation, which isolates the second query. The second query improves the paths of five forecaster architectures, and with TimesFM-3, \tc{} outperforms the trained path generator PathFM-300M on fps-bench.
\end{abstract}

\section{Introduction}\label{sec:intro}
\begin{figure}[t]
\centering\small
\includegraphics[width=\columnwidth]{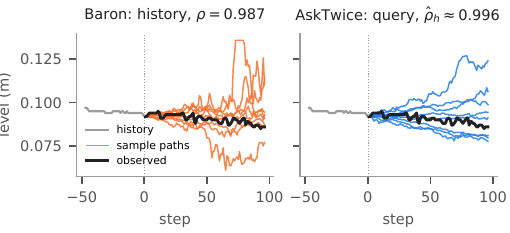}
\caption{Sample paths of a river level observed after the last model release, from the same model quantiles (grey: history; black: observed). Left: Baron's copula uses one correlation estimated from the history, 0.987. Right: \tc{} reads the correlation from a second query, about 0.996 for most steps. Both are close to one, but the historical paths move about twice as far per step and wander into the tails (Figure~\ref{fig:profiles}); \tc's paths stay smooth, as the observed level does. The window is the one with the median gain in CRPS of the maximum, not chosen by hand.}
\label{fig:teaser}
\end{figure}
Time-series foundation models such as Chronos-2, TimesFM-3 and TiRex \citep{ansari2025chronos2,jain2026timesfm3,auer2025tirex} forecast new series without task-specific training and lead the forecasting benchmarks \citep{shchur2025fev,aksu2024gift}, but they predict each future step separately and do not specify how the steps move together. Many decisions depend on that. A grid operator wants the probability that the load crosses a limit at any hour, and when the peak comes; a retailer wants the distribution of the weekly total. Flood warning systems issue ensembles of whole forecast hydrographs and report the probability of exceeding alert thresholds \citep{thielen2009efas}. Sampling the steps independently fails such questions: on our post-release data its 95\% interval for the path maximum contains the outcome in only 26\% of windows (64 paths; Appendix~\ref{app:extra}).

There are two ways to turn marginal forecasts into paths. The first borrows dependence from the past, by reordering samples with a rank template from historical observations \citep{clark2004schaake} or by fitting a copula to the context \citep{baron2025correlated,choi2026interweaving,radtke2026shuffler}. These methods are cheap and work with any forecaster, but they assume that the steps of the coming horizon depend on each other as the past did on average, whatever the model expects next (Figure~\ref{fig:teaser}, left). The second way learns dependence: a copula trained jointly with the forecaster \citep{salinas2019copula,drouin2022tactis}, a trained adapter on top of a frozen backbone \citep{redhead2026copuadapt,naskar2026cpss}, or a standalone generator of whole trajectories such as PathFM \citep{yao2026pathfm}. These can model dependence that changes along the horizon, but need training data and compute, and an adapter must be retrained for each backbone.

Forecasts of transformed series provide another source of information about future trajectories. \citet{deshpande2021coherent} train separate forecasters for aggregates of a path and reconcile them with the step forecasts into a joint Gaussian, and \citet{choudhry2026verifier} query a frozen forecaster on several transformations of its input, including first differences, and average the views as marginal forecasts. The first needs trained models and replaces the step forecasts by the reconciled Gaussian; the second produces no paths. We ask whether a frozen model's forecast of first differences can set the dependence between steps while its level quantiles stay as they are.

Consider a river whose level ten and eleven hours from now is uncertain, but whose change over that hour is tightly forecast. A higher-than-expected level at hour ten is then likely to persist into hour eleven. \tc{} asks the frozen model for the forecast of that change by giving it the differenced series, and uses the spread of the change, together with the spreads of the two levels, to set a correlation target for the adjacent steps (Figure~\ref{fig:method}); Figure~\ref{fig:teaser} shows the resulting paths for such a river. \tc{} samples paths from a Gaussian chain with these correlations and a shared Student scale, mapped through the original quantiles. It needs no training. The correlation is a proxy rather than an identified quantity, since quantile widths are not standard deviations and the two queries are separate forecasts (Section~\ref{sec:method}), so we judge it by the decisions and scores it leads to.

Across the post-release panel, \tc{} lowers the CRPS of the path maximum by 30\% against the historical AR(1) copula with 96 steps of history and by 15.5\% against the same sampler fed with the historical correlation, raises the coverage of the 95\% interval for the maximum from 80\% to 88\%, and lowers by 19\% the Brier score of the probability that the maximum over the next 96 steps exceeds the historical 99th percentile (Section~\ref{sec:copulas}, Appendix~\ref{app:decisions}). The second query gives a horizon-specific estimate of increment spread that a single historical correlation cannot express (Figure~\ref{fig:profiles}, Section~\ref{sec:query}). On fps-bench the second query improves all five forecaster architectures we tried (Table~\ref{tab:width}), and with 32 independently sampled paths \tc{} with TimesFM-3 outperforms the trained generator PathFM-300M (Section~\ref{sec:pathfm}).

\paragraph{Contributions.}
\begin{itemize}
\item \tc, a training-free adapter that turns any quantile forecaster accepting a differenced context into a path generator at the cost of one extra forward pass (Section~\ref{sec:method}, Figure~\ref{fig:method}).
\item A controlled comparison with historical copulas at identical marginals on data observed after every model's release, on path scores and decisions (Table~\ref{tab:copulas}, Figure~\ref{fig:gains}, Appendix~\ref{app:decisions}).
\item A comparison with the trained path generator PathFM at native marginals, and an exchange of temporal orders between the two generators on the same marginal samples (Table~\ref{tab:fps}, Section~\ref{sec:pathfm}).
\end{itemize}

\section{Related work}\label{sec:related}
\paragraph{Paths from marginal forecasts.} The Schaake shuffle takes its rank template from historical observations \citep{clark2004schaake}, while ensemble copula coupling uses the ranks of a raw forecast ensemble \citep{schefzik2013ecc}. For foundation models, \citet{baron2025correlated} fit a Gaussian AR(1) copula to the lag-one autocorrelation of the context, a method packaged for any forecaster by \citet{radtke2026shuffler}, and \citet{choi2026interweaving} couple fixed marginal samples with historical temporal and channel ranks. These methods estimate dependence from the history; \tc{} queries the forecaster. We compare with both on the same marginal forecasts. On the post-release panel the marginal distributions are identical; on fps-bench and the synthetic processes Baron keeps the exponential (IQF) tails of its reference implementation, which changes FPS by $-0.002$ to $+0.003$ (Table~\ref{tab:ladder}).

\paragraph{Multiple views of one forecaster.} \citet{deshpande2021coherent} note that the variance of a difference identifies a covariance and obtain it from trained aggregate forecasters; BGAA \citep{choudhry2026verifier} gates a frozen model's views of levels, first and seasonal differences by backtests. Section~\ref{sec:intro} contrasts both with \tc.

\paragraph{Learned adapters and path generators.} CopuAdapt learns an attentional copula over the samples of a frozen backbone \citep{redhead2026copuadapt}, and CPSS trains a scenario head on frozen TimesFM quantiles \citep{naskar2026cpss}. Both require training data. Gaussian-copula processes and TACTiS learn temporal copulas end to end \citep{salinas2019copula,drouin2022tactis}. Chronos samples token sequences \citep{ansari2024chronos}, Sundial draws from a generative head \citep{liu2025sundial}, and PathFM trains a flow-matching generator of trajectories \citep{yao2026pathfm}.

\paragraph{Correlation from variances.} The same variance identity reads implied correlations from currency option volatilities \citep{lopez2002implied}; matching a target correlation through monotone transforms of Gaussians is NORTA/ARTA \citep{cario1996arta,ghosh2003norta}, and a shared scale mixture gives the Student copula \citep{demarta2005t}.

\section{Method}\label{sec:method}
\begin{figure*}[t]
\centering
\includegraphics[width=.95\textwidth]{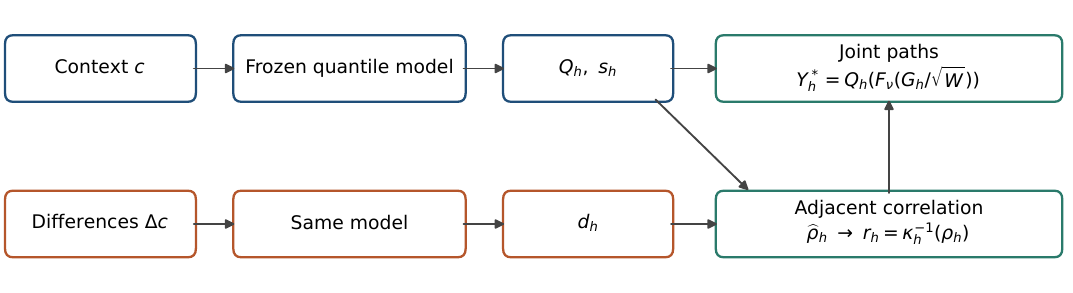}
\caption{\tc. One frozen model forecasts levels and first differences. Two level spreads and one difference spread give each adjacent correlation target, and paths are sampled through the original quantiles.}
\label{fig:method}
\end{figure*}

\subsection{Problem setting}\label{sec:problem}
At a forecast origin $T$ we observe the last $L$ values of a real-valued series, the context $c=(x_{T-L+1},\ldots,x_T)$, and want sample paths of the future $\mathbf Y=(Y_1,\ldots,Y_H)$, $Y_h=X_{T+h}$.

\paragraph{Forecaster.} A frozen forecaster $f$ maps a context to $H$ marginal predictive distributions, each given by a finite set of quantiles. We only call it, without training or reading its weights. We map its quantiles to a common grid of 21 levels and extend them to a quantile function $Q_h$ with distribution function $F_h=Q_h^{-1}$ (Appendix~\ref{app:impl}). The forecaster thus specifies every marginal law of $\mathbf Y$ but not their joint law. By Sklar's theorem \citep{sklar1959}, any joint law with these marginals can be written as
\begin{equation}\label{eq:sklar}
 \Pr(Y_1\le y_1,\ldots,Y_H\le y_H)=C\big(F_1(y_1),\ldots,F_H(y_H)\big)
\end{equation}
for a copula $C$ on $[0,1]^H$, and the marginals leave $C$ free.

\paragraph{Goal.} We call a sampler that turns fixed marginals $Q_{1:H}$ into paths, that is, a choice of $C$, a \emph{completion}. We seek a completion that
\begin{enumerate}\setlength\itemsep{0pt}
\item keeps the marginals: each generated $Y^*_h$ has quantile function $Q_h$, so that the model's step-wise skill is kept;
\item needs no training and no data beyond $c$ and further calls to $f$;
\item makes the correlation of neighboring steps, $\Corr(Y^*_{h-1},Y^*_h)$, approximately equal to a target $\rho_h$ derived from the model's forecasts for this context rather than from the history alone.
\end{enumerate}
A historical copula fits $C$ to the context. Sections~\ref{sec:queries}--\ref{sec:target} obtain $\rho_h$ from a second forecast instead, and Section~\ref{sec:sampler} constructs $C$. Completions are judged by proper scores of the paths and by decisions taken from them (Section~\ref{sec:setup}).

\subsection{Two queries and three scales}\label{sec:queries}\label{sec:scales}
A historical copula uses one persistence for the whole horizon. The model can forecast how the spread of increments changes along the horizon, for example near a daily peak or after a level shift (Figure~\ref{fig:profiles}), and the level scales alone do not show this.

\tc{} (Figure~\ref{fig:method}) calls $f$ on the context and on its first differences $\Delta c=(x_{T-L+2}-x_{T-L+1},\ldots,x_T-x_{T-1})$:
\begin{equation}\label{eq:queries}
 Q_h=f(c)_h,\qquad D_h=f(\Delta c)_h .
\end{equation}
The model reads $\Delta c$ as an ordinary series, so $D_h$ is its forecast of the increment $Y_h-Y_{h-1}$. From each set of quantiles we read a robust scale,
\begin{equation}\label{eq:width}
 w(Q)=\frac{1}{3}\sum_{p\in\{0.75,\,0.90,\,0.95\}}\frac{Q(p)-Q(1-p)}{2\,\Phi^{-1}(p)},
\end{equation}
and set $s_h=w(Q_h)$, $d_h=w(D_h)$. This scale equals the standard deviation for a Gaussian law and ignores the extreme levels, which frozen models estimate least reliably.

\subsection{Adjacent correlation}\label{sec:target}
Since
\[
\Var(Y_h-Y_{h-1})=\Var Y_{h-1}+\Var Y_h-2\Cov(Y_{h-1},Y_h),
\]
solving for the correlation gives
\begin{equation}\label{eq:rho}
 \widehat\rho_h=\frac{s_{h-1}^2+s_h^2-d_h^2}{2\,s_{h-1}s_h},\qquad h=2,\ldots,H .
\end{equation}
For fixed level spreads, a narrower forecast distribution for the increment implies a higher adjacent correlation.

For conditional standard deviations this is exactly the correlation (Appendix~\ref{app:proofs}).

In practice the scales are quantile spreads from two separate calls, the differenced context loses the initial level, and the two answers need not be coherent: $\widehat\rho_h$ leaves $[-1,1]$ on 3.7\% of the 13.6 million edges of our archive panel. We therefore treat it as a target derived from the forecast and judge it by the paths it produces. For numerical stability we divide the three scales of each edge by their maximum, which leaves $\widehat\rho_h$ unchanged, and clip, $\rho_h=\clip(\widehat\rho_h,-0.99,0.999)$ (eq.~\ref{eq:clip} in Appendix~\ref{app:impl}).

\subsection{Calibration and sampling}\label{sec:norta}\label{sec:sampler}
Eq.~\eqref{eq:rho} gives the desired correlation of the levels. Paths are drawn from a Gaussian chain and mapped to the original scale through $Q_h$, and this mapping changes correlation when $Q_h$ is skewed or heavy-tailed, so we calibrate the chain's coefficient $r_h$ to the target. With $(Z,Z')$ standard bivariate normal with correlation $r$, let $\kappa_h(r)=\Corr(Q_{h-1}(\Phi(Z)),Q_h(\Phi(Z')))$ and set $r_h=\kappa_h^{-1}(\rho_h)$ (NORTA; \citealp{cario1996arta,ghosh2003norta}). The shared Student scale introduced below makes the final match approximate. Each path then draws a scale $W\sim\chi^2_\nu/\nu$, with $\chi^2_\nu$ the chi-squared distribution with $\nu$ degrees of freedom, a start $G_1\sim N(0,1)$ and iid innovations $\epsilon_h\sim N(0,1)$, and sets
\begin{equation}\label{eq:path}
\begin{aligned}
 G_h&=r_hG_{h-1}+\sqrt{1-r_h^2}\,\epsilon_h,\\
 Y^*_h&=Q_h\big(F_\nu(G_h/\sqrt W)\big),
\end{aligned}
\end{equation}
with $F_\nu$ the Student-$t$ CDF and $\nu=8$. The chain carries the adjacent correlations; the shared scale $W$ makes a path's steps extreme together (a Student copula, \citealp{demarta2005t}), which helps the maximum. Nothing generated is fed back into $f$, and the whole method costs one extra forward pass per model. Algorithm~\ref{alg:tc8} lists the steps; Appendix~\ref{app:impl} gives the numerical details.

\begin{algorithm*}[t]
\caption{\tc{} for one series}
\label{alg:tc8}
\begin{algorithmic}[1]
\STATE {\bfseries Input:} frozen forecaster $f$, window $c$, horizon $H$, paths $M$, $\nu=8$
\STATE $Q_{1:H}\gets f(c)$;\; $D_{1:H}\gets f(\Delta c)$
\STATE $s_h\gets w(Q_h)$,\; $d_h\gets w(D_h)$ for all $h$
\FOR{$h=2$ {\bfseries to} $H$}
\STATE $\mu\gets\max(s_{h-1},s_h,d_h)$, or $1$ if this is $0$;\; $(\tilde s,\tilde s',\tilde d)\gets(s_{h-1},s_h,d_h)/\mu$
\STATE $\rho_h\gets\clip\big[(\tilde s^2+\tilde s'^2-\tilde d^2)/(2\tilde s\tilde s'+10^{-9})\big]$
\STATE $r_h\gets\kappa_h^{-1}(\rho_h)$; if $Q_{h-1}$ or $Q_h$ is constant, $r_h\gets\rho_h$
\ENDFOR
\FOR{$m=1$ {\bfseries to} $M$}
\STATE draw $W\sim\chi^2_\nu/\nu$, $G_1\sim N(0,1)$; for $h\ge2$: $G_h\gets r_hG_{h-1}+\sqrt{1-r_h^2}\,\epsilon_h$
\STATE $y^{(m)}_h\gets Q_h\big(F_\nu(G_h/\sqrt W)\big)$ for all $h$
\ENDFOR
\end{algorithmic}
\end{algorithm*}

\section{Experiments}\label{sec:exp}
\subsection{Setup}\label{sec:setup}
To test the claims of Section~\ref{sec:intro}, we ask three questions. Do paths from \tc{} score better and support better decisions than paths built from the history on the same quantiles (Section~\ref{sec:copulas} and Appendix~\ref{app:decisions})? Is the gain due to the second query or to the sampler (Section~\ref{sec:query})? And how does \tc{} compare with a trained path generator (Section~\ref{sec:pathfm})? To answer the first two, every completion receives the same quantiles and random numbers, so with matching tails the differences come from the temporal dependence alone (Table~\ref{tab:ladder} separates Baron's fps-bench tails).

\paragraph{Baselines.}\label{sec:backbones} We compare \tc{} with four completions.
\begin{itemize}\setlength\itemsep{0pt}\raggedright
\item \textbf{Independent}: each step sampled on its own.
\item \textbf{Baron}: Gaussian AR(1) copula on the lag-one autocorrelation of the context, with exponential (IQF) tails on fps-bench and the synthetic processes \citep{baron2025correlated}.
\item \textbf{Choi}: rank AR(1) copula, our univariate version of the historical ranks of \citet{choi2026interweaving}.
\item \textbf{PathFM}: a trained generator of trajectories, run with its own sampler and, on fps-bench, the authors' code and inputs \citep{yao2026pathfm}.
\end{itemize}
Controls in Section~\ref{sec:query} keep \tc's sampler and change only the increment widths or the correlation target, which separates the effect of the query from that of the sampler. Backbones are Chronos-2, TimesFM-3 \citep{jain2026timesfm3,google2026timesfm3} and \emph{the ensemble}, which averages the quantiles of Chronos-2 and Timestral-209M for both queries \citep{ansari2025chronos2,petralia2026timestral}; on fps-bench we also report Timestral alone and a TimesFM-3 + Timestral ensemble. Inputs are in Appendix~\ref{app:impl}. Channels of multivariate series are sampled separately.

\begin{figure}[t]
\centering
\includegraphics[width=\columnwidth]{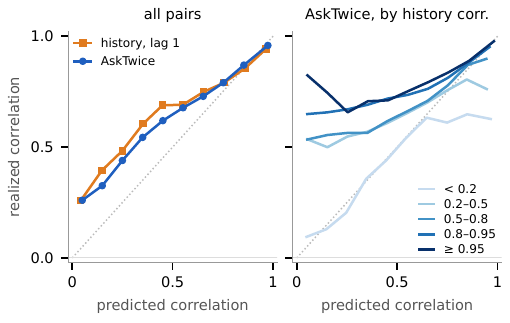}
\caption{The predicted correlations carry signal beyond the history: among windows with similar historical lag-one autocorrelation (right, five groups), pairs with a higher positive \tc{} target have more strongly correlated errors. Realized correlation of standardized errors $(Y_h-\text{median})/s_h$ in bins of the prediction (width 0.1, more than 200 pairs), archive panel at $L=96$, 511 and 2048 (7.5 million window--step pairs). Left: \tc{} and the lag-one autocorrelation of the whole history; dotted: the diagonal. Only nonnegative predictions are shown; negative ones are not reliable (Section~\ref{sec:query}).}
\label{fig:rel}
\end{figure}

\paragraph{Data.} Foundation models may have seen public archives during training, so our main data are observed after every model we use was released.
\begin{itemize}\setlength\itemsep{0pt}\raggedright
\item \textbf{Post-release panel} (main results; Tables~\ref{tab:decisions} and~\ref{tab:copulas}): targets after 30 October 2026 15:56 UTC, when the PathFM weights were uploaded. It covers 32 sources in 11 domains: energy, hydrology, weather, air quality, mobility, web traffic, space weather, prices, ocean, solar and radiation (Table~\ref{tab:sources}). Each of its 150 cells pairs a dataset with a history length $L\in\{96,511,2048,8096\}$, and it has 20{,}714 windows with 96-step targets, each origin counted once. Within a series and history length the targets do not overlap, except for 234 MTA windows on 78 hourly series whose origins are 29 to 95 hours apart. It was built in three stages, and the criteria for the last two were fixed before their results were seen (Appendix~\ref{app:fresh}).
\item \textbf{fps-bench} (Tables~\ref{tab:fps}, \ref{tab:ladder}): the path benchmark released with PathFM \citep{yao2026pathfm}. It takes 94 tasks of fev-bench \citep{shchur2025fev}, grouped into 33 source groups; each task has several rolling forecast origins and often several series, and every forecast is scored on 32 sample paths with the authors' code.
\item \textbf{Replications}: the panel's sources with data in October 2026, and 12 of them in October--November 2024 (Table~\ref{tab:pathfm}, Appendix~\ref{app:copulas}).
\item \textbf{Archive}: 309 cells from 56 sources before the cutoff, used for the comparison with PathFM, its training corpus and the reliability of the targets (Section~\ref{sec:pathfm}, Figure~\ref{fig:rel}).
\item \textbf{GIFT-Eval}: 73 cells with horizons of 480--900 steps, used for the order exchange and the far-dependence tests (Appendices~\ref{app:order} and~\ref{app:fail}) \citep{aksu2024gift}.
\end{itemize}
Decisions use 512 paths per window, panel path scores 64, and fps-bench 32, as in its protocol.

\paragraph{Evaluation.} We judge paths in two ways. First, by five decisions a user would take from them (fixed before the run):
\begin{itemize}\setlength\itemsep{0pt}\raggedright
\item \textbf{Interval}: does the central 95\% interval of the paths' maximum, or of their total, contain the observed one?
\item \textbf{Peak}: is the observed peak within two steps of the modal peak step, the step at which most paths peak?
\item \textbf{Exceedance}: the Brier score (squared error) of the predicted probability that the maximum exceeds the 99th or the 90th percentile of the history. At $L=96$ these thresholds are crossed in 50\% and 70\% of windows, so the event is a rise above recent levels rather than a rare extreme.
\item \textbf{Warning}: protect whenever the probability of exceeding the 90th percentile is above 0.3, at cost 0.3 against a loss of 1 if unprotected.
\item \textbf{Order}: the newsvendor cost of ordering the 0.95 quantile of the total.
\end{itemize}
Second, by standard proper scores for paths: the energy score on levels (ES) and on increments (DES), the variogram score (VS), and the CRPS of the total, the maximum and the first-passage time \citep{gneiting2007proper,scheuerer2015variogram,pinson2013discrimination}. fps-bench combines these six into its forecast path skill (FPS). For every task and score, the loss is divided by that of a seasonal-naive forecast on the same task; the ratios are clipped to $[0.01,100]$, their logarithms are averaged over tasks and scores, and $\mathrm{FPS}=1-\exp(\text{mean})$ (Appendix~\ref{app:scores}). FPS is zero for seasonal naive and has a maximum attainable value of 0.99 under clipping, so higher is better; at the observed level of about 0.53, a gain of 0.01 FPS corresponds to a geometric-mean loss about 2\% lower.

We report how much lower the loss of \tc{} is, in percent, $100\,(1-\ell_{\text{\tc}}/\ell_{\text{other}})$, with the ratio averaged on the log scale: positive means \tc{} is better. Some appendix tables give the same quantity in log points, $100\log(\ell_{\text{other}}/\ell_{\text{\tc}})$, which is close to the percentage for small values (10 log points are 9.5\%, 36 are 30\%). The ratio is taken within each cell, between mean losses of the two methods on the same windows, so it does not depend on the units or scale of the series; we then average it over the cells of a source and give every source equal weight. FPS normalizes in the same way, by a reference forecast on the same task. Differences in coverage and peak rates are in percentage points (pp). We show $L=96$ first, since short histories are common (new series, sensors and products, or a history cut after a regime change) and are where estimates from the past are weakest.

\paragraph{Protocol.} The degrees of freedom $\nu=8$, the quantile levels, clipping and the ensemble guard were fixed on a separate benchmark of 34 datasets. Intervals are 95\% bootstrap intervals over sources (panel) or source groups (fps-bench), paired on identical windows. The primary contrast is \tc{} against Baron, a historical copula; secondary comparisons are not corrected for multiple testing.

\subsection{Path scores}\label{sec:copulas}
\begin{table*}[t]
\caption{Path scores on the post-release panel: how much lower the loss of \tc{} is than that of each historical copula and of its own sampler fed with the historical lag-one correlation instead of the second query, in percent (geometric mean over sources of the ratio of mean losses on identical windows; 64 paths, ensemble marginals), with 95\% source intervals. Bold: \tc{} significantly better; italic: significantly worse.}
\label{tab:copulas}
\centering\small
\setlength{\tabcolsep}{5pt}
\begin{tabular}{@{}lrrrr@{}}
\toprule
& $L=96$ & $L=511$ & $L=2048$ & $L=8096$\\
& 52 cells, 32 sources & 46 cells, 29 sources & 39 cells, 28 sources & 13 cells, 11 sources\\
\midrule
\multicolumn{5}{@{}l}{\emph{vs Baron}}\\
CRPS of the maximum & $\mathbf{+30.4}$ \ci{$+23.1$}{$+37.2$} & $\mathbf{+7.4}$ \ci{$+4.0$}{$+10.9$} & $\mathbf{+4.3}$ \ci{$+0.4$}{$+8.6$} & $+5.4$ \ci{$-3.1$}{$+13.6$}\\
variogram score & $\mathbf{+9.6}$ \ci{$+6.4$}{$+12.8$} & $\mathbf{+2.4}$ \ci{$+0.6$}{$+4.6$} & $+2.6$ \ci{$-1.1$}{$+7.6$} & $+0.1$ \ci{$-5.3$}{$+4.6$}\\
energy score & $\mathbf{+2.8}$ \ci{$+1.4$}{$+4.7$} & $\mathbf{+0.5}$ \ci{$+0.1$}{$+0.8$} & $+0.1$ \ci{$-0.3$}{$+0.5$} & $-0.8$ \ci{$-2.3$}{$+0.4$}\\
CRPS of the total & $\mathbf{+2.0}$ \ci{$+0.2$}{$+4.3$} & $+0.2$ \ci{$-0.6$}{$+1.2$} & $+0.3$ \ci{$-0.7$}{$+1.3$} & $-0.2$ \ci{$-2.7$}{$+2.1$}\\
\midrule
\multicolumn{5}{@{}l}{\emph{vs Choi}}\\
CRPS of the maximum & $\mathbf{+38.8}$ \ci{$+30.5$}{$+46.6$} & $\mathbf{+9.4}$ \ci{$+5.0$}{$+14.2$} & $\mathbf{+7.2}$ \ci{$+0.5$}{$+15.7$} & $+5.0$ \ci{$-2.1$}{$+12.0$}\\
variogram score & $\mathbf{+15.2}$ \ci{$+10.7$}{$+19.8$} & $\mathbf{+3.8}$ \ci{$+1.5$}{$+6.5$} & $+4.2$ \ci{$-0.7$}{$+11.1$} & $+0.3$ \ci{$-4.9$}{$+4.4$}\\
energy score & $\mathbf{+3.4}$ \ci{$+1.9$}{$+5.4$} & $\mathbf{+0.6}$ \ci{$+0.2$}{$+1.0$} & $+0.4$ \ci{$-0.2$}{$+1.2$} & $-0.7$ \ci{$-2.0$}{$+0.5$}\\
CRPS of the total & $+2.0$ \ci{$-0.0$}{$+4.5$} & $+0.3$ \ci{$-0.6$}{$+1.3$} & $+0.2$ \ci{$-0.8$}{$+1.1$} & $+0.1$ \ci{$-2.3$}{$+2.0$}\\
\midrule
\multicolumn{5}{@{}l}{\emph{vs the same sampler with the historical correlation}}\\
CRPS of the maximum & $\mathbf{+15.5}$ \ci{$+9.8$}{$+21.0$} & $\mathbf{+3.2}$ \ci{$+0.8$}{$+5.8$} & $+1.8$ \ci{$-0.9$}{$+4.9$} & $+2.6$ \ci{$-4.1$}{$+9.4$}\\
variogram score & $\mathbf{+6.6}$ \ci{$+4.1$}{$+9.3$} & $+1.1$ \ci{$-0.1$}{$+2.6$} & $+1.1$ \ci{$-1.6$}{$+4.6$} & $-1.6$ \ci{$-5.8$}{$+1.9$}\\
energy score & $\mathbf{+1.3}$ \ci{$+0.4$}{$+2.4$} & $+0.2$ \ci{$-0.1$}{$+0.4$} & $-0.1$ \ci{$-0.4$}{$+0.3$} & $-1.2$ \ci{$-2.5$}{$+0.1$}\\
CRPS of the total & $+1.0$ \ci{$-0.3$}{$+2.4$} & $-0.4$ \ci{$-1.1$}{$+0.3$} & $+0.0$ \ci{$-0.9$}{$+0.9$} & $-0.9$ \ci{$-3.4$}{$+1.2$}\\
\bottomrule
\end{tabular}
\end{table*}

\begin{table*}[t]
\caption{FPS on fps-bench (higher is better) and differences with 95\% intervals. In the second block Timestral receives covariates. Details in Appendix~\ref{app:scores}.}
\label{tab:fps}
\centering\small
\setlength{\tabcolsep}{5pt}
\begin{tabular}{@{}lrrrrr@{}}
\toprule
Backbone & Baron & Choi & \tc{} & \tc{} $-$ Baron & \tc{} $-$ PathFM-300M\\
\midrule
Chronos-2 & 0.5201 & 0.5186 & \textbf{0.5313} & $+.011$ \ci{$+.007$}{$+.015$} & $-.005$ \ci{$-.013$}{$+.003$}\\
TimesFM-3 & 0.5430 & 0.5477 & \textbf{0.5530} & $+.010$ \ci{$+.007$}{$+.014$} & $+.017$ \ci{$+.004$}{$+.032$}\\
Chronos-2 + Timestral & 0.5241 & 0.5232 & \textbf{0.5374} & $+.013$ \ci{$+.008$}{$+.018$} & $+.001$ \ci{$-.012$}{$+.014$}\\
\midrule
\multicolumn{6}{@{}l}{\emph{Timestral with covariates}}\\
Timestral & 0.5474 & 0.5459 & \textbf{0.5586} & $+.011$ \ci{$+.007$}{$+.016$} & $+.022$ \ci{$+.007$}{$+.036$}\\
Chronos-2 + Timestral & 0.5436 & 0.5418 & \textbf{0.5544} & $+.011$ \ci{$+.006$}{$+.015$} & $+.018$ \ci{$+.008$}{$+.028$}\\
TimesFM-3 + Timestral & 0.5531 & 0.5571 & \textbf{0.5654} & $+.012$ \ci{$+.008$}{$+.016$} & $+.029$ \ci{$+.016$}{$+.043$}\\
\bottomrule
\end{tabular}
\end{table*}

Table~\ref{tab:copulas} scores the paths on the post-release panel with marginal forecasts from the Chronos-2 + Timestral-209M ensemble and 64 paths per window. With 96 steps of history \tc{} lowers the CRPS of the maximum by 30\% against Baron and by 39\% against Choi, and also lowers ES and VS. Against its own sampler fed with the historical lag-one correlation, which changes only the correlation target, the gain is 15.5\% [9.8, 21.0], so about half of the gain over Baron, in log terms, comes from the second query and the rest from the sampler; at $L=2048$ the gain over Baron shrinks to 4\% (7\% over Choi, and 1.8\%, not significant, over the same sampler with the historical correlation), and older cohorts repeat the pattern (Appendix~\ref{app:copulas}). On fps-bench, with full histories, \tc{} improves FPS over Baron by 0.010--0.013 on three backbones (Table~\ref{tab:fps}), mostly through the maximum, the first passage and VS (Appendix~\ref{app:components}).

\paragraph{Decisions.} Decisions taken from the paths agree with the scores (Appendix~\ref{app:decisions}). With 96 steps of history the 95\% interval of the maximum contains the outcome in 88\% of windows with \tc{} against 80\% with Baron and 73\% with Choi, and the Brier score of the probability that the maximum exceeds the 99th percentile of the history is 19\% lower than with Baron. Orders on the total do not improve.

\begin{figure*}[t]
\centering
\includegraphics[width=.95\textwidth]{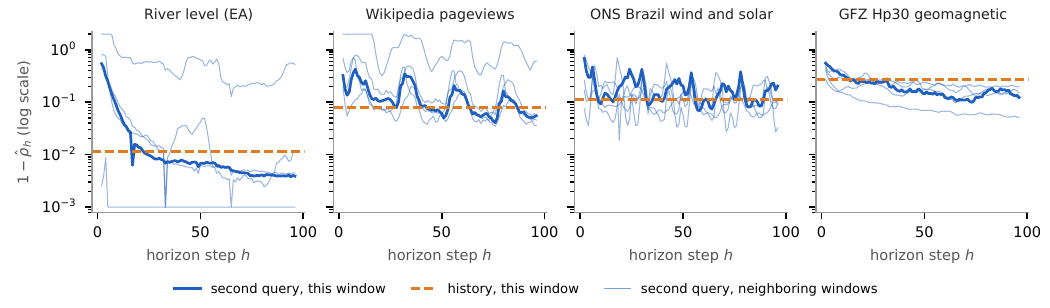}
\caption{A second query tells the sampler where along the horizon the path stays smooth; one historical correlation cannot. One minus the adjacent correlation target, $1-\widehat\rho_h$, on a log scale (small: the path moves little per step), at $L=96$ on the post-release panel. Thick: the window with the median mean target among windows with two neighbors on each side; thin: the four neighboring windows of the same series; dashed: the historical lag-one correlation of the thick window.}
\label{fig:profiles}
\end{figure*}
\begin{figure}[t]
\centering
\includegraphics[width=\columnwidth]{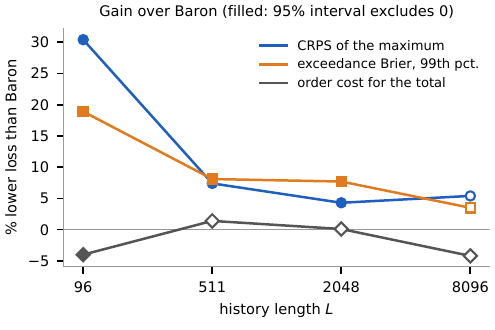}
\caption{The gain is largest with short histories and does not reach totals: \tc{} against Baron on the post-release panel by history length (how much lower the loss of \tc{} is, in percent; CRPS of the maximum with 64 paths, as Table~\ref{tab:copulas}; exceedance Brier score and order cost with 512 paths; filled markers: 95\% source interval excludes zero).}
\label{fig:gains}
\end{figure}

\subsection{Processes with known dependence}\label{sec:synth}
\begin{table*}[t]
\caption{Synthetic processes with known dependence, $L=96$ observations of history (mean of TimesFM-3 and Chronos-2; 500 windows per process, horizon 96, 512 paths; every column is averaged over the two forecasters, and the intervals resample the same windows for both). Error of $\rho_h$: mean absolute difference between the adjacent correlation target and the true conditional correlation, for \tc{} and for the historical lag-one correlation used by Baron, over pairs of steps whose conditional variances are both positive. Scores: how much lower the loss of \tc{} is than that of Baron (B) and Choi (C), in percent; bold: \tc{} significantly better, italic: significantly worse (95\% window intervals). Coverage: percent of windows whose maximum falls in the central 95\% interval of the paths\textquotesingle{} maximum.}
\label{tab:synth96}
\centering\small
\setlength{\tabcolsep}{4.5pt}
\begin{tabular}{@{}lrrrrrrr@{\hspace{8pt}}r@{}}
\toprule
& error of $\rho_h$ & \multicolumn{2}{c}{CRPS of maximum} & \multicolumn{2}{c}{CRPS of total} & \multicolumn{2}{c}{energy score} & coverage of max.\\
\cmidrule(lr){3-4}\cmidrule(lr){5-6}\cmidrule(lr){7-8}
process & \tc{} / history & vs B & vs C & vs B & vs C & vs B & vs C & \tc{} / B / C\\
\midrule
\multicolumn{9}{@{}l}{\emph{stationary}}\\
white noise & 0.168 / 0.085 & $\mathbf{+34.3}$ & $\mathbf{+34.2}$ & $\mathbf{+0.9}$ & $\mathbf{+2.5}$ & $\mathbf{+0.5}$ & $\mathbf{+0.5}$ & 97 / 70 / 70\\
AR(1), $\phi=0.5$ & 0.159 / 0.074 & $\mathbf{+48.7}$ & $\mathbf{+46.4}$ & $\mathbf{+2.6}$ & $\mathbf{+3.2}$ & $\mathbf{+1.2}$ & $\mathbf{+1.1}$ & 95 / 61 / 62\\
AR(1), $\phi=0.95$ & 0.032 / 0.053 & $\mathbf{+46.1}$ & $\mathbf{+58.2}$ & $+0.1$ & $+1.0$ & $\mathbf{+2.9}$ & $\mathbf{+4.2}$ & 93 / 80 / 69\\
\multicolumn{9}{@{}l}{\emph{nonstationary}}\\
random walk & 0.030 / 0.051 & $\mathbf{+19.9}$ & $\mathbf{+39.8}$ & $+0.3$ & $\mathbf{+1.9}$ & $\mathbf{+0.7}$ & $\mathbf{+2.5}$ & 84 / 76 / 62\\
random walk, $t_3$ steps & 0.029 / 0.049 & $\mathbf{+17.2}$ & $\mathbf{+37.7}$ & $\mathbf{+1.6}$ & $\mathbf{+3.7}$ & $+0.3$ & $\mathbf{+1.8}$ & 83 / 77 / 62\\
ARIMA(1,1,0) & 0.013 / 0.015 & $\mathbf{+3.1}$ & $\mathbf{+15.0}$ & $+0.1$ & $\mathbf{+1.8}$ & $-0.2$ & $+0.2$ & 88 / 89 / 79\\
random walk + noise & 0.145 / 0.326 & $\mathbf{+41.8}$ & $\mathbf{+51.2}$ & $\mathbf{+6.8}$ & $\mathbf{+6.8}$ & $\mathbf{+1.5}$ & $\mathbf{+2.4}$ & 67 / 38 / 34\\
GARCH(1,1) price & 0.024 / 0.047 & $\mathbf{+21.3}$ & $\mathbf{+42.4}$ & $+0.6$ & $\mathbf{+2.4}$ & $\mathbf{+0.7}$ & $\mathbf{+2.5}$ & 83 / 73 / 60\\
\multicolumn{9}{@{}l}{\emph{deterministic pattern}}\\
daily cycle + AR(1) & 0.119 / 0.215 & $\mathit{-10.2}$ & $\mathbf{+11.7}$ & $\mathbf{+5.0}$ & $\mathbf{+2.0}$ & $\mathbf{+0.6}$ & $\mathbf{+1.2}$ & 94 / 98 / 96\\
linear trend + AR(1) & 0.342 / 0.284 & $-1.6$ & $\mathbf{+9.4}$ & $\mathbf{+7.8}$ & $\mathbf{+7.6}$ & $\mathbf{+2.3}$ & $\mathbf{+2.5}$ & 96 / 97 / 94\\
\multicolumn{9}{@{}l}{\emph{regimes and zeros}}\\
two hidden regimes & 0.239 / 0.233 & $\mathbf{+32.3}$ & $\mathbf{+47.9}$ & $+0.6$ & $\mathbf{+4.1}$ & $+0.0$ & $\mathbf{+0.9}$ & 82 / 59 / 48\\
daylight, zero at night & 0.113 / 0.021 & $-0.7$ & $+0.1$ & $\mathit{-4.4}$ & $\mathit{-3.6}$ & $\mathit{-1.2}$ & $\mathit{-0.4}$ & 62 / 69 / 66\\
\bottomrule
\end{tabular}
\end{table*}

To see on which kinds of series the gain arises, we simulate twelve processes whose joint law given the history is known (Table~\ref{tab:synth96}; Appendix~\ref{app:synth} defines each process and gives the tables for 512 observations and for each forecaster): stationary, nonstationary, with a deterministic pattern, with hidden regimes and with zeros. For each process we draw 500 series, forecast the next 96 steps with TimesFM-3 and with Chronos-2 from the last 96 or 512 observations, and obtain the true conditional correlation of adjacent steps from 4{,}000 paths simulated from the process given the observed history (a Kalman filter for the random walk with noise, a forward filter for the regimes). Table~\ref{tab:synth96} averages the two forecasters. With 96 observations \tc{} lowers the CRPS of the maximum significantly against Baron on nine of the twelve processes, by 3--49\%, and against Choi on eleven; it covers the maximum more often than Baron on eight. On the five nonstationary processes its target is 1.2 to 2.2 times closer to the true correlation than the historical one. The energy score changes by at most 4.2\%. On the daily cycle with 96 observations (four periods) the loss of \tc{} on the maximum is 10\% higher than Baron's, and 4\% lower with 512; on the linear trend the two are level with 96 observations, and \tc's loss is 52\% lower with 512. On the daylight process, whose nights are zero, the historical correlation is close to the true one on daytime pairs (error 0.02--0.03 against 0.10--0.11 for \tc), and the loss of \tc{} on the total is 2.7--4.4\% higher than Baron's. With 512 observations of white noise or an AR(1) process with $\phi=0.5$, the loss of \tc{} on the maximum is 15--19\% higher than that of Choi's rank copula. The two losses with 96 observations depend on the forecaster: the loss of \tc{} on the maximum is 29\% higher than Baron's on the daily cycle with Chronos-2 and 17\% higher on the trend with TimesFM-3, and lower on the other process with each.

\subsection{What the second query adds}\label{sec:query}
\begin{table}[t]
\caption{Increment-width intervention on 94 fps-bench tasks (32 iid paths, final sampler). Level quantiles, sampler and random numbers are identical; only $d_h$ changes from one historical width of the context's increments to the forecast width of the second query. TimesFM-3 is called on single channels. 95\% source-group intervals.}
\label{tab:width}
\centering\footnotesize
\setlength{\tabcolsep}{2pt}
\begin{tabular}{@{}lrrr@{}}
\toprule
Model & hist.\ $d$ & query $d_h$ & $\Delta$ FPS [95\%]\\
\midrule
TimesFM-3 & .5125 & .5238 & $+.0112$ \ci{$+.0069$}{$+.0173$}\\
Chronos-2 & .5208 & .5313 & $+.0105$ \ci{$+.0049$}{$+.0171$}\\
Timestral-209M & .5143 & .5236 & $+.0093$ \ci{$+.0028$}{$+.0173$}\\
Chronos-Bolt & .4584 & .4673 & $+.0089$ \ci{$+.0034$}{$+.0159$}\\
TiRex & .4853 & .4933 & $+.0081$ \ci{$+.0027$}{$+.0151$}\\
\bottomrule
\end{tabular}
\end{table}
\paragraph{One change at a time.} Table~\ref{tab:ladder} (Appendix~\ref{app:components}) goes from Baron's copula to \tc{} on fps-bench. The shared Student scale adds 0.002--0.007 FPS and the calibrated second-query target a further 0.005--0.009, and changing Baron's marginal map (exponential tails, probability-space interpolation) to ours changes FPS by $-0.002$ to $+0.003$.

\paragraph{The gain in maximum CRPS declines with longer histories at the same forecast origins.} Figure~\ref{fig:gains} shows the gain by history length. Re-forecasting 39 cells from their last 96, 511 and 2048 points at the same origins gives the same decline (32\%, 9\% and 4\% on the maximum over Baron; Table~\ref{tab:trunc}), so it is due to history length, not to different windows.

\paragraph{No history-based target matches the query.} On fps-bench every alternative we tried scores below it: recent-window and seasonal historical targets and correlations from the model's own backtest errors (Table~\ref{tab:ctrl}; the seasonal target is within noise on the ensemble), and increment widths from another series (Table~\ref{tab:ladder}). The effect holds on five architectures (Table~\ref{tab:width}). On fps-bench a caching policy that reuses the previous window's widths, with a fresh query at the first window of each series, is only 0.0007--0.0027 FPS behind the current query. On the panel, restricted to windows that do have a previous query, the exceedance Brier score with the previous widths is 6.6\% [2.7, 10.7] worse than with the current query (Appendix~\ref{app:extra}). Part of the profile of increment spread therefore belongs to the series and part to the origin.

\paragraph{Profiles along the horizon.} Figure~\ref{fig:profiles} shows what the query changes. For the river, after the first steps $1-\widehat\rho_h$ is two to three times smaller than the history's; since the per-step spread scales with $\sqrt{2(1-\rho)}$, this is the difference behind Figure~\ref{fig:teaser}. For Wikipedia pageviews the target follows the daily cycle, mostly above the history and touching it at the troughs; for the Brazilian plants it moves around the history with the daily cycle; for the geomagnetic index the query expects more persistence than the history. Neighboring windows often share the profile, the part that belongs to the series. The river exception (thin line near 0.5) is a window whose history is flat at the sensor's 1\,mm resolution and takes only two values, so the level and increment spreads are alike.

\paragraph{Reliability.} How closely do the targets track observed correlations? Pairs of steps with a predicted correlation near 0.45 have standardized errors that correlate at 0.62, so the targets understate dependence there; but realized correlations rise with the prediction, also within groups of similar historical autocorrelation (Figure~\ref{fig:rel}). The target does not work when it is negative (13\% of pairs, 3\% at the floor of $-0.99$): such pairs have positively correlated errors, 0.17--0.44, and their level forecasts are too narrow, so a negative target signals that the two queries disagree rather than a real alternation; setting these targets to zero changes FPS by at most 0.0007. The target is useful for how it ranks pairs and steps, not as a correlation forecast (Appendix~\ref{app:extra}).

\subsection{Against a trained generator}\label{sec:pathfm}\label{sec:dependence}
\paragraph{Native marginals.} On fps-bench, with 32 iid paths for every method, \tc{} with TimesFM-3 leads PathFM-300M by 0.017 FPS [0.004, 0.032] (at least 0.014 across PathFM seeds), and the TimesFM-3 + Timestral ensemble leads by 0.029 (Table~\ref{tab:fps}); with Chronos-2 \tc{} trails by 0.005. Much of the ensemble's lead is the backbone: with Baron's copula it is already 0.017 ahead, and \tc{} adds 0.012. \citet{yao2026pathfm} report 0.5341 for PathFM-300M with iid paths and 0.5458 with stratified paths. On the post-release panel the ensemble with \tc{} has a 2.6\% [1.0, 4.0] lower ES at $L\ge511$, mostly through the marginals; on archival targets PathFM-300M leads, mainly on sources in its training corpus (Appendices~\ref{app:single} and~\ref{app:leak}). \tc{} with Chronos-2 takes 21 ms per window against 39 ms for PathFM-300M (Table~\ref{tab:cost}).

\paragraph{Temporal order.} If each step keeps one generator's values and the other generator decides which values go together in a path, each order is better on its own values on fps-bench, while on GIFT-Eval horizons of 480--900 steps PathFM's ordering improves the CRPS of the maximum by 14.5\% (Appendix~\ref{app:order}).

\section{Limitations}\label{sec:fail}\label{sec:limits}\label{sec:more}
\begin{itemize}\setlength\itemsep{0pt}\raggedright
\item \textbf{Far dependence.} Orders on the total are not improved (Appendix~\ref{app:decisions}), and at horizons of 480--900 steps PathFM's ordering of the same values gives a better maximum. Totals depend on correlations beyond adjacent steps, which two queries do not identify, and frozen models answer further queries incoherently (Appendix~\ref{app:fail}).
\item \textbf{Long histories.} On the 13 cells with $L=8096$ no gain is significant, and ES is 0.8\% higher than with Baron.
\item \textbf{Channels and volatility.} Channels are sampled independently, and \tc's cross-channel variogram score is 7.2\% [0.2, 16.8] worse than PathFM's. GARCH(1,1) beats \tc{} by 5--6\% in ES on crypto returns at $L=96$.
\item \textbf{Scope of the comparisons.} We compare with one trained generator, whose seeds differ by up to 0.019 FPS (Appendix~\ref{app:order}), and did not run CopuAdapt or CPSS. Two appendix tables on PathFM (single backbones and the top of the order exchange) use the earlier sampler (Appendix~\ref{app:sampler}), which is within 0.002 FPS of the final one on fps-bench.
\item \textbf{Data.} The panel was extended after its first stage had been analyzed; the decision results hold on the first stage alone, but the lead over PathFM does not (Appendix~\ref{app:single}). Post-release targets cover about five weeks of one season. In a preregistered test on five UCI sources \tc{} lost to the rank copula on sum CRPS ($-2.3$ [$-5.1$, $+0.9$]).
\item \textbf{Inputs.} The forecaster must accept the differenced context, which is one step shorter and loses the level; models with a minimum context length or level-dependent inputs need care.
\end{itemize}

\section{Conclusion}
One extra query to a frozen forecaster gives paths that support better decisions than copulas fitted to the history: with short histories, intervals for the path maximum that contain the outcome more often, and better-scored exceedance probabilities up to 2048 steps of history. The gain holds across backbones, on fps-bench and on targets observed after every model was released. Orders on totals and very long horizons need dependence that two queries cannot identify.

\section*{Impact statement}
Path forecasts inform inventory, energy dispatch and risk limits. Overstated joint extremes inflate reserve requirements; understated persistence hides accumulated risk. We report where the method is miscalibrated so that users can check their own domain.

\section*{AI use disclosure}
Generative AI assisted with experiment implementation, data collection and literature search.

\setlength{\bibsep}{2.5pt plus 0.5pt}
\bibliography{references}

\begin{thebibliography}{33}
\providecommand{\natexlab}[1]{#1}
\providecommand{\url}[1]{\texttt{#1}}
\expandafter\ifx\csname urlstyle\endcsname\relax
  \providecommand{\doi}[1]{doi: #1}\else
  \providecommand{\doi}{doi: \begingroup \urlstyle{rm}\Url}\fi

\bibitem[Aksu et~al.(2024)Aksu, Woo, Liu, Liu, Liu, Savarese, Xiong, and
  Sahoo]{aksu2024gift}
Aksu, T., Woo, G., Liu, J., Liu, X., Liu, C., Savarese, S., Xiong, C., and
  Sahoo, D.
\newblock {GIFT-Eval}: A benchmark for general time series forecasting model
  evaluation.
\newblock \emph{arXiv preprint arXiv:2410.10393}, 2024.

\bibitem[Ansari et~al.(2024)]{ansari2024chronos}
Ansari, A.~F. et~al.
\newblock Chronos: Learning the language of time series.
\newblock \emph{arXiv preprint arXiv:2403.07815}, 2024.

\bibitem[Ansari et~al.(2025)]{ansari2025chronos2}
Ansari, A.~F. et~al.
\newblock Chronos-2: From univariate to universal forecasting.
\newblock \emph{arXiv preprint arXiv:2510.15821}, 2025.

\bibitem[Auer et~al.(2025)]{auer2025tirex}
Auer, A. et~al.
\newblock {TiRex}: Zero-shot forecasting across long and short horizons with
  enhanced in-context learning.
\newblock \emph{arXiv preprint arXiv:2505.23719}, 2025.

\bibitem[Baron et~al.(2025)Baron, Oreshkin, Ma, Zhang, Torkkola, Mahoney,
  Wilson, and Konstantinova]{baron2025correlated}
Baron, E., Oreshkin, B., Ma, R., Zhang, H., Torkkola, K., Mahoney, M.~W.,
  Wilson, A.~G., and Konstantinova, T.
\newblock Efficiently generating correlated sample paths from multi-step time
  series foundation models.
\newblock \emph{arXiv preprint arXiv:2510.02224}, 2025.

\bibitem[Cario \& Nelson(1996)Cario and Nelson]{cario1996arta}
Cario, M.~C. and Nelson, B.~L.
\newblock Autoregressive to anything: Time-series input processes for
  simulation.
\newblock \emph{Operations Research Letters}, 19\penalty0 (2):\penalty0 51--58,
  1996.
\newblock \doi{10.1016/0167-6377(96)00017-X}.

\bibitem[Choi et~al.(2026)Choi, Jang, Lee, and Kim]{choi2026interweaving}
Choi, J., Jang, J., Lee, S., and Kim, T.
\newblock Interweaving marginals into multivariate sample paths: Training-free
  dependence construction for probabilistic time series foundation models.
\newblock \emph{arXiv preprint arXiv:2609.25980}, 2026.

\bibitem[Choudhry et~al.(2026)Choudhry, Narayanan, Mallampalli, Li, Narasimhan,
  Shah, Prakash, and Agarwal]{choudhry2026verifier}
Choudhry, A., Narayanan, A., Mallampalli, R., Li, P.-h., Narasimhan, S.~S.,
  Shah, R., Prakash, B.~A., and Agarwal, S.
\newblock A verifier from the past: Test-time compute for time series
  foundation models.
\newblock \emph{arXiv preprint arXiv:2611.25171}, 2026.

\bibitem[Clark et~al.(2004)Clark, Gangopadhyay, Hay, Rajagopalan, and
  Wilby]{clark2004schaake}
Clark, M., Gangopadhyay, S., Hay, L., Rajagopalan, B., and Wilby, R.
\newblock The {S}chaake shuffle: A method for reconstructing space--time
  variability in forecasted precipitation and temperature fields.
\newblock \emph{Journal of Hydrometeorology}, 5\penalty0 (1):\penalty0
  243--262, 2004.

\bibitem[Demarta \& McNeil(2005)Demarta and McNeil]{demarta2005t}
Demarta, S. and McNeil, A.~J.
\newblock The {$t$} copula and related copulas.
\newblock \emph{International Statistical Review}, 73\penalty0 (1):\penalty0
  111--129, 2005.

\bibitem[Dempster(1972)]{dempster1972covariance}
Dempster, A.~P.
\newblock Covariance selection.
\newblock \emph{Biometrics}, 28\penalty0 (1):\penalty0 157--175, 1972.

\bibitem[Deshpande \& Sarawagi(2022)Deshpande and
  Sarawagi]{deshpande2021coherent}
Deshpande, P. and Sarawagi, S.
\newblock Coherent probabilistic aggregate queries on long-horizon forecasts.
\newblock In \emph{Proceedings of the Thirty-First International Joint
  Conference on Artificial Intelligence (IJCAI)}, pp.\  2916--2922, 2022.

\bibitem[Drouin et~al.(2022)Drouin, Marcotte, and Chapados]{drouin2022tactis}
Drouin, A., Marcotte, {\'E}., and Chapados, N.
\newblock {TACTiS}: Transformer-attentional copulas for time series.
\newblock \emph{arXiv preprint arXiv:2202.03528}, 2022.

\bibitem[Ghosh \& Henderson(2003)Ghosh and Henderson]{ghosh2003norta}
Ghosh, S. and Henderson, S.~G.
\newblock Behavior of the {NORTA} method for correlated random vector
  generation as the dimension increases.
\newblock \emph{ACM Transactions on Modeling and Computer Simulation},
  13\penalty0 (3), 2003.

\bibitem[Gneiting \& Raftery(2007)Gneiting and Raftery]{gneiting2007proper}
Gneiting, T. and Raftery, A.~E.
\newblock Strictly proper scoring rules, prediction, and estimation.
\newblock \emph{Journal of the American Statistical Association}, 102\penalty0
  (477):\penalty0 359--378, 2007.

\bibitem[{Google Research}(2026)]{google2026timesfm3}
{Google Research}.
\newblock {TimesFM 3.0 PyTorch}: Model card and checkpoint.
\newblock \url{https://huggingface.co/google/timesfm-3.0-pytorch}, 2026.

\bibitem[Grone et~al.(1984)Grone, Johnson, S{\'a}, and
  Wolkowicz]{grone1984positive}
Grone, R., Johnson, C.~R., S{\'a}, E.~M., and Wolkowicz, H.
\newblock Positive definite completions of partial {H}ermitian matrices.
\newblock \emph{Linear Algebra and its Applications}, 58:\penalty0 109--124,
  1984.

\bibitem[Jain \& Sen(2026)Jain and Sen]{jain2026timesfm3}
Jain, A. and Sen, R.
\newblock {TimesFM 3}: A zero-shot foundation model for multivariate
  forecasting.
\newblock Google Research blog,
  \url{https://research.google/blog/timesfm-3-a-zero-shot-foundation-model-for-multivariate-forecasting/},
  accessed 7 December 2026, 2026.

\bibitem[Liu et~al.(2025)Liu, Qin, Shi, Chen, Yang, Huang, Wang, and
  Long]{liu2025sundial}
Liu, Y., Qin, G., Shi, Z., Chen, Z., Yang, C., Huang, X., Wang, J., and Long,
  M.
\newblock {Sundial}: A family of highly capable time series foundation models.
\newblock In \emph{Proceedings of the 42nd International Conference on Machine
  Learning}, 2025.
\newblock URL \url{https://arxiv.org/abs/2502.00816}.

\bibitem[Naskar et~al.(2026)Naskar, Nath, Koley, and Ganguly]{naskar2026cpss}
Naskar, A., Nath, P., Koley, P., and Ganguly, N.
\newblock Conditional projective scenario systems for long-horizon joint
  forecasting.
\newblock \emph{arXiv preprint arXiv:2612.00100}, 2026.

\bibitem[Park et~al.(2021)Park, Maddix, Aubet, Kan, Gasthaus, and
  Wang]{park2022quantile}
Park, Y., Maddix, D., Aubet, F.-X., Kan, K., Gasthaus, J., and Wang, Y.
\newblock Learning quantile functions without quantile crossing for
  distribution-free time series forecasting.
\newblock \emph{arXiv preprint arXiv:2111.06581}, 2021.

\bibitem[Petralia et~al.(2026)Petralia, Gavaudan, Joosen, Goffinet, Kurle,
  El~Ouahidi, et~al.]{petralia2026timestral}
Petralia, A., Gavaudan, A., Joosen, A., Goffinet, E., Kurle, R., El~Ouahidi,
  Y., et~al.
\newblock Timestral.
\newblock \emph{arXiv preprint arXiv:2610.37585}, 2026.

\bibitem[Pinson \& Tastu(2013)Pinson and Tastu]{pinson2013discrimination}
Pinson, P. and Tastu, J.
\newblock Discrimination ability of the energy score.
\newblock \emph{Technical University of Denmark, DTU Informatics}, 2013.

\bibitem[Radtke(2026)]{radtke2026shuffler}
Radtke, T.
\newblock Shuffler: Sample paths from any model.
\newblock \url{https://github.com/timradtke/shuffler}, 2026.

\bibitem[Redhead et~al.(2026)Redhead, Lee, Barker, Crowley, Elvira, Gouk, and
  Storkey]{redhead2026copuadapt}
Redhead, B., Lee, T., Barker, C., Crowley, E., Elvira, V., Gouk, H., and
  Storkey, A.
\newblock {CopuAdapt}: Adapting time series foundation models with attentional
  copulas.
\newblock In \emph{KDD Workshop on Mining and Learning from Time Series
  (MiLeTS)}, 2026.

\bibitem[Salinas et~al.(2019)Salinas, Bohlke-Schneider, Callot, Medico, and
  Gasthaus]{salinas2019copula}
Salinas, D., Bohlke-Schneider, M., Callot, L., Medico, R., and Gasthaus, J.
\newblock High-dimensional multivariate forecasting with low-rank {G}aussian
  copula processes.
\newblock \emph{arXiv preprint arXiv:1910.03002}, 2019.

\bibitem[Schefzik et~al.(2013)Schefzik, Thorarinsdottir, and
  Gneiting]{schefzik2013ecc}
Schefzik, R., Thorarinsdottir, T.~L., and Gneiting, T.
\newblock Uncertainty quantification in complex simulation models using
  ensemble copula coupling.
\newblock \emph{Statistical Science}, 28\penalty0 (4):\penalty0 616--640, 2013.
\newblock \doi{10.1214/13-STS443}.

\bibitem[Scheuerer \& Hamill(2015)Scheuerer and Hamill]{scheuerer2015variogram}
Scheuerer, M. and Hamill, T.~M.
\newblock Variogram-based proper scoring rules for probabilistic forecasts of
  multivariate quantities.
\newblock \emph{Monthly Weather Review}, 143\penalty0 (4):\penalty0 1321--1334,
  2015.

\bibitem[Shchur et~al.(2025)]{shchur2025fev}
Shchur, O. et~al.
\newblock fev-bench: A realistic benchmark for time series forecasting.
\newblock \emph{arXiv preprint arXiv:2509.26468}, 2025.

\bibitem[Sklar(1959)]{sklar1959}
Sklar, A.
\newblock Fonctions de r{\'e}partition {\`a} $n$ dimensions et leurs marges.
\newblock \emph{Publications de l'Institut de Statistique de l'Universit{\'e}
  de Paris}, 8:\penalty0 229--231, 1959.

\bibitem[Thielen et~al.(2009)Thielen, Bartholmes, Ramos, and
  de~Roo]{thielen2009efas}
Thielen, J., Bartholmes, J., Ramos, M.-H., and de~Roo, A.
\newblock The {European Flood Alert System} -- part 1: Concept and development.
\newblock \emph{Hydrology and Earth System Sciences}, 13\penalty0 (2):\penalty0
  125--140, 2009.

\bibitem[Walter \& Lopez(2000)Walter and Lopez]{lopez2002implied}
Walter, C. and Lopez, J.~A.
\newblock Is implied correlation worth calculating? {Evidence} from foreign
  exchange options and historical data.
\newblock Technical Report 2000-02, Federal Reserve Bank of San Francisco,
  2000.
\newblock URL \url{https://www.frbsf.org/wp-content/uploads/wp00-02.pdf}.

\bibitem[Yao et~al.(2026)Yao, Zhang, Yu, Han, Ansari, Zhang, Bohlke-Schneider,
  and Wang]{yao2026pathfm}
Yao, J., Zhang, X., Yu, A., Han, B., Ansari, A.~F., Zhang, S.,
  Bohlke-Schneider, M., and Wang, B.
\newblock {PathFM}: Fast generative forecasting of multivariate trajectories.
\newblock \emph{arXiv preprint arXiv:2610.22358v2}, 2026.

\end{thebibliography}
\bibliographystyle{icml2027}

\clearpage
\appendix
\onecolumn
\section{Properties of the sampler}\label{app:proofs}\label{sec:props}
Each $G_h$ is standard normal and independent of $W$, so $G_h/\sqrt W$ is Student-$t$ and $Y^*_h$ has quantile function $Q_h$ exactly, whatever the coefficients. Among Gaussian vectors with given adjacent correlations, the latent chain has maximal entropy \citep{dempster1972covariance}: it adds no structure to the latent Gaussian beyond the adjacent coefficients, and its correlations at longer lags are the products $r_{i+1}\cdots r_j$ that follow from them. This statement concerns the latent chain, not the copula of the paths: the shared scale $W$ adds tail dependence that the two queries do not determine (Appendix~\ref{app:impl}). Nor can the two queries supply more: the laws of all levels and all adjacent differences do not determine the law of the horizon sum (Proposition~\ref{prop:nonid}), so correlations beyond neighboring steps, which drive the total, remain a modeling choice.

\begin{proposition}[What two queries cannot identify]\label{prop:nonid}
The laws of all levels $Y_h$ and of all adjacent differences $Y_h-Y_{h-1}$ do not determine the law of the horizon sum. For three jointly Gaussian unit-variance levels with zero adjacent covariances and $\Cov(Y_1,Y_3)=a$, every $a\in[-1,1]$ is admissible and $\Var(Y_1+Y_2+Y_3)=3+2a$.
\end{proposition}
\begin{proof}
The matrix with unit diagonal, zero adjacent entries and corner $a$ has eigenvalues $1,1\pm a$, so it is positive semidefinite for $|a|\le1$. Marginals are $N(0,1)$ and both adjacent differences $N(0,2)$ for every such $a$, while $\Var(Y_1+Y_2+Y_3)=3+2a$.
\end{proof}

\paragraph{Adjacent correlation.} With $\mathcal F_T$ the information up to the origin and $s_h,d_h$ conditional standard deviations, $d_h^2=s_h^2+s_{h-1}^2-2\Cov(Y_{h-1},Y_h\mid\mathcal F_T)$; divide by $2s_{h-1}s_h$. $|\widehat\rho_h|\le1$ iff $(s_h-s_{h-1})^2\le d_h^2\le(s_h+s_{h-1})^2$.

\paragraph{Exact marginals.} $G_1\sim N(0,1)$, and if $G_{h-1}\sim N(0,1)$ then $G_h=r_hG_{h-1}+\sqrt{1-r_h^2}\,\epsilon_h$ has variance $r_h^2+1-r_h^2=1$, so every $G_h$ is standard normal. Since $W\sim\chi^2_\nu/\nu$ is independent of $G_h$, $G_h/\sqrt W\sim t_\nu$ and $U_h=F_\nu(G_h/\sqrt W)$ is uniform; $Y^*_h=Q_h(U_h)$ has quantile function $Q_h$.

\paragraph{Maximum entropy.} The given entries form a band whose graph is a path, which is chordal, so a positive definite completion exists \citep{grone1984positive}. For a Gaussian vector with correlation matrix $R$, maximizing $\log\det R$ subject to fixed entries on the edges of a graph gives a completion whose inverse is zero off those edges \citep{dempster1972covariance}: the first-order condition sets $\partial\log\det R/\partial R_{ij}=(R^{-1})_{ij}=0$ for every free pair, and $\log\det$ is strictly concave, so the maximizer is unique. A tridiagonal inverse means that $G_h$ is conditionally independent of $G_{1:h-2}$ given $G_{h-1}$, which is the chain $G_h=r_hG_{h-1}+\sqrt{1-r_h^2}\,\epsilon_h$. Its correlations are $R_{ij}=\prod_{h=i+1}^{j}r_h$, and it attains the given adjacent entries. The statement concerns the latent Gaussian vector; entropy is not invariant under the marginal maps $Q_h\circ F_\nu$, so it does not transfer to the output law.

\paragraph{Achieved correlation.} On 5{,}037 adjacent TimesFM-3 pairs, numerical integration gives a median absolute error to the clipped target of 0.00037 for the Gaussian chain and 0.00096 for the earlier persistence-mixture sampler (Appendix~\ref{app:sampler}). Of the 13.6 million edges of the archive panel, 3.7\% have raw targets outside $[-1,1]$ and 7.5\% hit the NORTA bound.

\section{Implementation details}\label{app:impl}
\paragraph{Quantile grid.} Chronos-2 and Timestral return 21 levels ($0.01,0.05,0.10,\ldots,0.95,0.99$); TimesFM-3, TiRex and Chronos-Bolt return the nine deciles. We map every model's quantiles to the 21-level grid by linear interpolation in normal scores $\Phi^{-1}(\pi)$ inside the returned range and linear extrapolation outside it (the identity for Chronos-2 and Timestral), and extend the grid to $Q_h:(0,1)\to\mathbb R$ by the same rule. These tails are lighter than the exponential IQF tails of \citet{park2022quantile}; the sampler imposes no non-negativity constraint. TimesFM-3 is called with its default positivity option, which clamps the returned quantiles at zero when the context is nonnegative; only the extrapolated tails can then fall below zero. All samplers receive the same gridded quantiles. For decile models only $[0.1,0.9]$ in \eqref{eq:width} comes from the model; the other levels are interpolated or extrapolated. Crossed quantiles are removed by sorting.

\paragraph{Queries.} $D_h$ refers to the increment ending at $T+h$ (with $Y_0=x_T$), so the first edge between two future levels uses $D_2$. Both queries use the same weights and horizon; the difference context has one value fewer; in the fps-bench adapters for TimesFM-3 and Timestral the missing first difference is imputed so that both queries have the same length and share the covariate arrays. With covariates, only the targets are differenced. The two queries can share one batch.

\paragraph{Regularization.} We divide each edge's widths $(s_{h-1},s_h,d_h)$ by their maximum (by one if all are zero), so the target does not depend on the units of the series, add $10^{-9}$ to the denominator of \eqref{eq:rho} and clip,
\begin{equation}\label{eq:clip}
 \rho_h=\clip\big(\widehat\rho_h,\,-0.99,\,0.999\big),
\end{equation}
asymmetrically because near-unit positive correlations are common (a random walk gives $\sqrt{(h-1)/h}$) while strongly negative ones are rare and not realized outside returns; both bounds were fixed on the development benchmark. If all three widths of an edge vanish the target is zero; if both level widths vanish but the increment width does not, the two queries disagree and the target is clipped to $-0.99$. When $Q_{h-1}$ or $Q_h$ is constant, $\kappa_h$ is undefined and we set $r_h=\rho_h$; the constant step itself is unaffected, and $r_h$ only links its neighbors through the latent chain. On the archive panel 7.5\% of edges hit the attainable bound of the calibration. At $h=1$ the level and increment widths should coincide because $x_T$ is known, yet their median ratio is 0.83 for Chronos-2 (5--95\%: 0.47--2.18).

\paragraph{Calibration.} $\kappa_h$ is continuous and nondecreasing in $r$ \citep{cario1996arta}. A target outside the attainable range is clipped to the nearest endpoint of $[\kappa_h(-0.99),\kappa_h(0.999)]$ and then inverted \citep{ghosh2003norta}. Writing $Q_h(\Phi(z))-\mathbb EQ_h=\sum_{k\ge1}c_{hk}\mathrm{He}_k(z)/\sqrt{k!}$, Mehler's formula gives
\begin{equation}\label{eq:mehler}
 \Cov\!\big(Q_{h-1}(\Phi(Z)),Q_h(\Phi(Z'))\big)=\sum_{k\ge1}c_{h-1,k}\,c_{hk}\,r^k ,
\end{equation}
truncated at degree 12, with coefficients from 64-point Gauss--Hermite quadrature, inverted by 20 bisection steps on $[0,0.999]$ or $[-0.99,0]$. The calibration is for the Gaussian copula while $W$ makes it Student; this leaves the marginals exact and changes the achieved output correlation by 0.008 at the median on 168{,}586 Chronos-2 edges (0.005 without $W$).

\paragraph{Shared scale and clipping.} For $\nu=8$ the upper tail dependence of an adjacent pair is about 0.12 at $r=0.5$ and 0.51 at $r=0.9$, against zero for the Gaussian chain. It is not identified by the two queries; we keep it because it improves the CRPS of the maximum and report the sampler with and without it. Quantiles and generated values are clipped to the context range extended by three times its width on each side, identically for every completion; by \emph{identical marginals} we mean shared quantile knots, tails and clipping band. Clipping changes 0.007\% of generated values on fps-bench (21{,}382 of 287 million for the ensemble); PathFM draws are scored unclipped, as produced by the authors' sampler.
 An earlier version of the sampler also mixed two persistence branches per path; it adds at most 0.0017 FPS and is reported as an ablation (Appendix~\ref{app:sampler}).

\paragraph{Backbones.} Chronos-2 and TimesFM-3 receive joint targets and past and known-future covariates, and TimesFM-3 uses symmetric averaging, as in Google's FEV adapter. The ensemble uses four calls and falls back to one model if the other returns non-finite values or a 5--95\% width above twenty times the context range. Each channel gets its own $W$ and innovations.

\section{Scores}\label{app:scores}
For a scalar path functional $A$ the CRPS against observation $y$ is $\mathbb E|A-y|-\tfrac12\mathbb E|A-A'|$; the distribution of a sum is obtained by summing within each path. With $\ell_{tk}$ the loss of task $t$ and component $k$ and $\ell^0_{tk}$ that of seasonal naive,
\[
\mathrm{FPS}=1-\exp\Big(\frac1{6N}\sum_{t=1}^N\sum_{k=1}^6\log\clip(\ell_{tk}/\ell^0_{tk},0.01,100)\Big).
\]

\paragraph{fps-bench runs.} Every row of Table~\ref{tab:fps} uses one pipeline and the authors' scorer, 94 tasks and 32 iid paths. Baron (AR(1)/IQF) uses exponential tails, Choi and \tc{} linear ones (Table~\ref{tab:ladder} separates the tails). TimesFM-3 is called as in Google's FEV adapter. In the first block Timestral is called on single channels without covariates; the second block, run later, passes it the same targets and covariates, and all ensembles we built are shown. Native PathFM draws score 0.5330 (126M) and 0.5362 (300M). Over four random-number seeds the standard deviation of every completion is at most 0.0008, and the gain of \tc{} over AR(1)/IQF stays within 0.0095--0.0133. Panel tables use ensemble quantiles and 64 iid paths unless stated; the October 2026 and October--November 2024 cohorts are described in Appendix~\ref{app:fresh}.

\paragraph{Reproducing fps-bench baselines.} Our AR(1)/IQF baseline gives 0.520 with Chronos-2, as in Table~14 of \citet{yao2026pathfm}, and 0.543 with TimesFM-3 against their 0.537 with 32 iid paths (0.545 with 32 stratified paths). The task set, seasonal-naive reference and aggregation are the same, and the TimesFM-3 difference exceeds our seed spread; its source, probably in how the forecasts were generated, is unresolved. Six fev-bench tasks are excluded from fps-bench because no item has a fully observed horizon and a finite threshold, so the authors' scorer leaves their first-passage loss undefined.

\section{Post-release panel}\label{app:fresh}
The criteria for stages 2 and 3 were open data, a step of one hour or finer, real measurements and coverage from 20 August to 4 December 2026. Context 8096 is the largest that fits 8{,}192 steps with the horizon; 511 and 2048 match the archive panel. October 2026 and October--November 2024 cohorts of the same sources serve as replications.

\begin{table}[H]
\caption{Post-release panel sources. Cells are dataset--context combinations ($L\in\{96,511,2048,8096\}$); windows are 96-step targets, each forecast origin counted once (1{,}432 repeated windows removed). Post-release: targets after 30 October 2026 15:56 UTC; October: targets 1--30 October 2026. The first block is stage 1; sources in the second block were added in December 2026 (stages 2--3); all are open data.}
\label{tab:sources}
\centering\small
\begin{tabular}{@{}lllrrrr@{}}
\toprule
Source & Domain & Step & \multicolumn{2}{c}{post-release cells / windows} & \multicolumn{2}{c}{October cells / windows}\\
\midrule
Binance, 40 crypto assets & prices & 5 min--1 h & 15 & 3{,}073 & -- & --\\
Kraken FX & prices & 15 min & 1 & 10 & -- & --\\
NOAA CO-OPS water level & hydrology & 6 min & 19 & 1{,}923 & -- & --\\
Pegel Online, German rivers & hydrology & 15 min & 3 & 270 & -- & --\\
DWD wind & weather & 10 min--1 h & 6 & 360 & -- & --\\
ASOS/IEM wind & weather & 5 min--1 h & 6 & 702 & -- & --\\
ERA5-Land stations & weather & 1 h & 5 & 470 & -- & --\\
USGS NWIS discharge & hydrology & 15 min & 3 & 650 & -- & --\\
MTA NYC ridership & mobility & 1 h & 5 & 981 & -- & --\\
RTE France regional load & energy & 15 min & 3 & 650 & -- & --\\
AEMO Australia demand, price & energy & 5 min & 18 & 2{,}607 & -- & --\\
\midrule
Energinet Denmark & energy & 1 min & 4 & 690 & 4 & 690\\
Elexon GB generation by fuel & energy & 5 min & 4 & 690 & 4 & 690\\
NDBC buoys & ocean & 10 min & 3 & 470 & 2 & 185\\
Elia Belgium load, wind & energy & 15 min & 4 & 597 & 3 & 498\\
SMARD Germany/Austria & energy & 15 min & 4 & 690 & 3 & 650\\
IESO Ontario zonal demand & energy & 1 h & 3 & 264 & 3 & 231\\
Paris bicycle counters & mobility & 1 h & 2 & 480 & 1 & 180\\
Melbourne pedestrian counters & mobility & 1 h & 3 & 589 & 2 & 498\\
Wikipedia pageviews & web traffic & 1 h & 3 & 560 & 2 & 410\\
Environment Agency river levels & hydrology & 15 min & 4 & 690 & 3 & 650\\
Irish buoy network & ocean & 1 h & 3 & 132 & 2 & 168\\
UBA NO$_2$ monitors & air quality & 1 h & 2 & 130 & 2 & 163\\
NESO GB demand & energy & 30 min & 3 & 102 & 3 & 82\\
New Zealand nodal prices & prices & 30 min & 3 & 490 & 3 & 410\\
ONS Brazil wind and solar plants & energy & 1 h & 3 & 320 & 2 & 224\\
USCRN soil moisture & hydrology & 1 h & 3 & 305 & 2 & 246\\
ECCC air temperature & weather & 1 h & 3 & 378 & 2 & 322\\
EPA RadNet dose rate & radiation & 1 h & 1 & 10 & 1 & 11\\
GFZ Hp30 geomagnetic index & space weather & 30 min & 3 & 51 & 3 & 41\\
USGS magnetometers & space weather & 1 min & 4 & 690 & 4 & 690\\
MeteoSwiss global radiation & solar & 10 min & 4 & 690 & 4 & 690\\
\midrule
Total & 11 domains & & 150 & 20{,}714 & 55 & 7{,}729\\
\bottomrule
\end{tabular}
\end{table}

\section{Decisions from the paths}\label{sec:decisions}\label{app:decisions}
Table~\ref{tab:decisions} takes the five decisions of Section~\ref{sec:setup} from 512 paths per window, with the same marginals as Table~\ref{tab:copulas}. The decisions agree with the scores.

\begin{table}[H]
\caption{Decisions from 512 paths per window on the post-release panel. Coverage and peak: percent of windows. Loss rows (Brier, cost): log points relative to \tc; positive means a higher loss for the other method. Width row: log ratio of the width of the 95\% interval of the maximum; positive means a wider interval, which is not a loss by itself. Bold: the 95\% interval of the difference to \tc{} excludes zero. prev.\ uses the previous window's difference query where one exists (about half of the windows) and the current one otherwise. Definitions are in Section~\ref{sec:setup}.}
\label{tab:decisions}
\centering\small
\setlength{\tabcolsep}{6pt}
\begin{tabular}{@{}lrrrrr@{}}
\toprule
& Baron & Baron$+t_8$ & Choi & prev. & \tc\\
\midrule
\multicolumn{6}{@{}l}{\emph{$L=96$: 52 cells, 32 sources, 9{,}569 windows}}\\
coverage, maximum (\%) & \textbf{80} & \textbf{83} & \textbf{73} & \textbf{87} & 88\\
coverage, total (\%) & \textbf{83} & \textbf{84} & \textbf{81} & 89 & 89\\
peak within 2 steps (\%) & \textbf{18.4} & 18.8 & \textbf{17.7} & 19.9 & 19.9\\
exceedance 99th pct., Brier & $\mathbf{+21.0}$ & $\mathbf{+13.9}$ & $\mathbf{+30.5}$ & $\mathbf{+4.9}$ & 0\\
exceedance 90th pct., Brier & $-2.1$ & $+0.8$ & $+5.3$ & $+2.0$ & 0\\
width of max interval & $\mathbf{+9.4}$ & $\mathbf{+6.8}$ & $\mathbf{+10.2}$ & $+0.0$ & 0.0\\
warning, cost & $+2.2$ & $+2.4$ & $+4.7$ & $-0.6$ & 0\\
order for the total, cost & $\mathbf{-3.9}$ & $-3.2$ & $-5.3$ & $\mathbf{-2.9}$ & 0\\
\midrule
\multicolumn{6}{@{}l}{\emph{$L=511$: 46 cells, 29 sources, 6{,}414 windows}}\\
coverage, maximum (\%) & 89 & 90 & \textbf{88} & 89 & 90\\
coverage, total (\%) & 87 & 87 & \textbf{86} & 89 & 88\\
peak within 2 steps (\%) & 28.4 & 28.4 & \textbf{27.6} & 28.9 & 28.7\\
exceedance 99th pct., Brier & $\mathbf{+8.5}$ & $\mathbf{+4.7}$ & $\mathbf{+10.8}$ & $\mathbf{+1.4}$ & 0\\
exceedance 90th pct., Brier & $+0.8$ & $+0.6$ & $+4.4$ & $+0.8$ & 0\\
width of max interval & $\mathbf{+11.2}$ & $\mathbf{+7.2}$ & $\mathbf{+11.2}$ & $\mathbf{+0.4}$ & 0.0\\
warning, cost & $+0.8$ & $+1.2$ & $+1.3$ & $-0.8$ & 0\\
order for the total, cost & $+1.4$ & $+0.5$ & $+1.4$ & $-1.1$ & 0\\
\bottomrule
\end{tabular}
\end{table}

\textbf{Coverage of the maximum and exceedances improve.} With 96 steps of history, the 95\% interval of the maximum contains the outcome in 88\% of windows with \tc, against 80\% with Baron and 73\% with Choi, and at the 99th percentile of the history the exceedance Brier score is 21--31 log points lower than with Baron and Choi. The historical intervals are wider, so they are misplaced rather than too narrow. Adding \tc's shared Student scale to Baron (Baron$+t_8$) closes part of the gap.

\textbf{The height of the maximum improves, its timing hardly.} The modal peak step falls within two steps of the observed peak in 19.9\% of windows with \tc{} against 17.7--18.8\% with the historical copulas. At the 90th percentile no historical copula differs significantly from \tc.

\textbf{With longer histories the gap narrows.} At 511 and 2048 steps coverage of the maximum differs by at most 2 pp across methods, while \tc{} keeps better exceedance probabilities at the 99th percentile up to 2048 steps (8.5 and 8.0 [2.0, 15.3] log points over Baron at 511 and 2048; Figure~\ref{fig:gains}, Table~\ref{tab:declong}).

\textbf{Part of the query belongs to the series.} The column prev.\ uses the previous window's difference query where one exists (about half of the windows at $L=96$) and the current one otherwise; Section~\ref{sec:query} discusses what it keeps.

\textbf{Totals do not improve.} The newsvendor cost is 3.2--5.3 log points lower with historical copulas, borderline for Baron (3.9 [0.0, 8.1]). The total depends on correlations at all lags, which two queries do not identify (Proposition~\ref{prop:nonid} in Appendix~\ref{app:proofs}).

The coverage and exceedance results hold on the first stage of the panel alone, collected before any analysis; further checks (64 paths, a Schaake shuffle, calibration of the marginals) are in Appendix~\ref{app:extra}.

\section{Synthetic processes}\label{app:synth}
Each process is simulated for 600 burn-in steps, then $L\in\{96,512\}$ observed steps and 96 target steps; $\varepsilon_t$ and $\eta_t$ are independent standard normal, and the cycle has period 24. The true joint law of the 96 target steps given the observed history is sampled with 4{,}000 paths, and the true adjacent correlation is their sample correlation.
\begin{itemize}
\item \emph{White noise}, $x_t=\varepsilon_t$. Steps are independent and the history says nothing about the future; the true adjacent correlation is 0.
\item \emph{AR(1)}, $x_t=\phi x_{t-1}+\varepsilon_t$ with $\phi=0.5$ (short memory, the target steps are almost independent) and $\phi=0.95$ (slow return to the mean, the path stays on one side of the mean for tens of steps).
\item \emph{Random walk}, $x_t=x_{t-1}+\varepsilon_t$: the spread grows with the horizon and adjacent levels become almost perfectly correlated. \emph{Random walk with $t_3$ steps}: the same with Student-$t_3$ increments scaled to unit variance, so single jumps are large.
\item \emph{ARIMA(1,1,0)}: the increments are AR(1) with $\phi=0.6$, so a rise tends to continue; the last increment is known and fixes the start of the momentum.
\item \emph{Random walk + noise} (local level): a hidden level $\mu_t=\mu_{t-1}+0.3\,\eta_t$ observed as $x_t=\mu_t+\varepsilon_t$. The noise dominates the first target steps, so their correlation is low, and the level dominates later ones; the true law uses the Kalman filter of the level.
\item \emph{GARCH(1,1) price}: returns $r_t=\sigma_t\varepsilon_t$ with $\sigma_t^2=0.05+0.1\,r_{t-1}^2+0.85\,\sigma_{t-1}^2$ and price $x_t=100+\sum_{s\le t}r_s$. A random walk whose volatility clusters; the current volatility is known from the history.
\item \emph{Daily cycle + AR(1)}: $x_t=2\sin(2\pi t/24)+u_t$, $u_t$ AR(1) with $\phi=0.7$ and innovation standard deviation 0.5. The cycle is deterministic; only the AR part is uncertain, while the lag-one correlation of the history mostly reflects the cycle.
\item \emph{Linear trend + AR(1)}: $x_t=0.05\,t+u_t$, $u_t$ AR(1) with $\phi=0.5$. The trend is deterministic; the trend inflates the lag-one correlation of the history, the more so the longer the history, while the uncertain part has short memory.
\item \emph{Two hidden regimes}: $x_t=\pm2+\varepsilon_t$, where the sign is a Markov chain that keeps its state with probability 0.98. The future depends on the current regime and on possible switches; the true law uses the forward filter of the regime.
\item \emph{Daylight, zero at night}: $x_t=5\max\{0,\sin(2\pi t/24)\}\,e^{u_t}$, $u_t$ AR(1) with $\phi=0.9$ and innovation standard deviation 0.3. Half of the steps are exactly zero, and the day values carry multiplicative noise that persists from one day to the next.
\end{itemize}
Completions use the same forecasts: Baron (Gaussian AR(1) on the lag-one correlation of the levels, quantiles interpolated between the deciles with exponential IQF tails beyond them), Choi (Gaussian AR(1) on the lag-one rank correlation, quantile function of Section~\ref{sec:method}) and \tc{} (Algorithm~\ref{alg:tc8}); 512 paths per window. Intervals are 95\% bootstrap intervals over the 500 windows. Pairs of steps that contain a night value of the daylight process, including the steps where the cycle crosses zero, have no correlation, because such a value is zero with certainty; they make up 58--59\% of its pairs (55 or 56 of 95) and are left out of the target errors. Table~\ref{tab:synth512} repeats Table~\ref{tab:synth96} with 512 observations, and Tables~\ref{tab:synthtf96}--\ref{tab:synthc512} give each forecaster separately; both see the same series.
\begin{table*}[t]
\caption{As Table~\ref{tab:synth96}, with the mean of TimesFM-3 and Chronos-2 and $L=512$ observations of history.}
\label{tab:synth512}
\centering\small
\setlength{\tabcolsep}{4.5pt}
\begin{tabular}{@{}lrrrrrrr@{\hspace{8pt}}r@{}}
\toprule
& error of $\rho_h$ & \multicolumn{2}{c}{CRPS of maximum} & \multicolumn{2}{c}{CRPS of total} & \multicolumn{2}{c}{energy score} & coverage of max.\\
\cmidrule(lr){3-4}\cmidrule(lr){5-6}\cmidrule(lr){7-8}
process & \tc{} / history & vs B & vs C & vs B & vs C & vs B & vs C & \tc{} / B / C\\
\midrule
\multicolumn{9}{@{}l}{\emph{stationary}}\\
white noise & 0.055 / 0.040 & $\mathbf{+26.0}$ & $\mathit{-19.4}$ & $-0.7$ & $-0.4$ & $\mathbf{+0.2}$ & $+0.0$ & 96 / 91 / 93\\
AR(1), $\phi=0.5$ & 0.047 / 0.034 & $\mathbf{+20.1}$ & $\mathit{-15.2}$ & $-0.5$ & $-0.3$ & $\mathbf{+0.1}$ & $+0.0$ & 94 / 95 / 93\\
AR(1), $\phi=0.95$ & 0.018 / 0.020 & $\mathbf{+18.2}$ & $\mathbf{+18.0}$ & $-0.8$ & $\mathit{-1.4}$ & $\mathbf{+0.9}$ & $\mathbf{+0.7}$ & 94 / 94 / 90\\
\multicolumn{9}{@{}l}{\emph{nonstationary}}\\
random walk & 0.007 / 0.017 & $\mathbf{+5.0}$ & $\mathbf{+11.2}$ & $-0.2$ & $+0.0$ & $+0.2$ & $\mathbf{+0.6}$ & 93 / 96 / 92\\
random walk, $t_3$ steps & 0.008 / 0.017 & $\mathbf{+4.9}$ & $\mathbf{+10.9}$ & $+0.0$ & $+0.5$ & $+0.0$ & $\mathbf{+0.7}$ & 94 / 96 / 94\\
ARIMA(1,1,0) & 0.003 / 0.010 & $-0.4$ & $-0.7$ & $+0.0$ & $+0.0$ & $-0.5$ & $\mathit{-0.9}$ & 92 / 96 / 94\\
random walk + noise & 0.072 / 0.143 & $\mathbf{+23.8}$ & $\mathbf{+24.8}$ & $\mathit{-1.8}$ & $\mathbf{+0.8}$ & $+0.1$ & $\mathbf{+0.5}$ & 71 / 66 / 59\\
GARCH(1,1) price & 0.007 / 0.017 & $\mathbf{+5.6}$ & $\mathbf{+13.3}$ & $\mathit{-0.7}$ & $-0.1$ & $+0.4$ & $\mathbf{+1.1}$ & 90 / 96 / 91\\
\multicolumn{9}{@{}l}{\emph{deterministic pattern}}\\
daily cycle + AR(1) & 0.051 / 0.216 & $\mathbf{+4.3}$ & $\mathbf{+3.1}$ & $\mathbf{+11.7}$ & $\mathbf{+6.4}$ & $\mathbf{+0.7}$ & $\mathbf{+0.3}$ & 95 / 99 / 97\\
linear trend + AR(1) & 0.080 / 0.489 & $\mathbf{+51.8}$ & $\mathbf{+43.0}$ & $\mathbf{+30.4}$ & $\mathbf{+24.8}$ & $\mathbf{+0.7}$ & $\mathbf{+0.4}$ & 96 / 96 / 94\\
\multicolumn{9}{@{}l}{\emph{regimes and zeros}}\\
two hidden regimes & 0.146 / 0.054 & $\mathbf{+37.0}$ & $\mathbf{+18.6}$ & $\mathit{-2.2}$ & $\mathbf{+4.7}$ & $\mathit{-0.5}$ & $+0.1$ & 90 / 90 / 84\\
daylight, zero at night & 0.101 / 0.029 & $+0.2$ & $+0.2$ & $\mathit{-2.7}$ & $\mathit{-2.4}$ & $\mathit{-0.4}$ & $\mathit{-0.3}$ & 74 / 80 / 78\\
\bottomrule
\end{tabular}
\end{table*}

\begin{table*}[t]
\caption{As Table~\ref{tab:synth96}, with TimesFM-3 alone and $L=96$ observations of history.}
\label{tab:synthtf96}
\centering\small
\setlength{\tabcolsep}{4.5pt}
\begin{tabular}{@{}lrrrrrrr@{\hspace{8pt}}r@{}}
\toprule
& error of $\rho_h$ & \multicolumn{2}{c}{CRPS of maximum} & \multicolumn{2}{c}{CRPS of total} & \multicolumn{2}{c}{energy score} & coverage of max.\\
\cmidrule(lr){3-4}\cmidrule(lr){5-6}\cmidrule(lr){7-8}
process & \tc{} / history & vs B & vs C & vs B & vs C & vs B & vs C & \tc{} / B / C\\
\midrule
\multicolumn{9}{@{}l}{\emph{stationary}}\\
white noise & 0.166 / 0.085 & $\mathbf{+56.3}$ & $\mathbf{+20.2}$ & $\mathbf{+1.1}$ & $\mathbf{+1.6}$ & $\mathbf{+0.8}$ & $\mathbf{+0.1}$ & 97 / 73 / 82\\
AR(1), $\phi=0.5$ & 0.146 / 0.074 & $\mathbf{+62.2}$ & $\mathbf{+38.7}$ & $\mathbf{+1.7}$ & $\mathbf{+2.3}$ & $\mathbf{+1.7}$ & $\mathbf{+0.5}$ & 96 / 64 / 69\\
AR(1), $\phi=0.95$ & 0.031 / 0.053 & $\mathbf{+46.6}$ & $\mathbf{+50.7}$ & $+0.0$ & $+0.8$ & $\mathbf{+3.3}$ & $\mathbf{+2.8}$ & 91 / 82 / 70\\
\multicolumn{9}{@{}l}{\emph{nonstationary}}\\
random walk & 0.038 / 0.051 & $\mathbf{+17.2}$ & $\mathbf{+29.2}$ & $\mathit{-1.0}$ & $\mathbf{+2.0}$ & $\mathbf{+0.4}$ & $\mathbf{+1.5}$ & 76 / 71 / 56\\
random walk, $t_3$ steps & 0.040 / 0.049 & $\mathbf{+17.8}$ & $\mathbf{+28.8}$ & $+0.2$ & $\mathbf{+3.8}$ & $+0.0$ & $\mathbf{+1.2}$ & 73 / 72 / 56\\
ARIMA(1,1,0) & 0.015 / 0.015 & $\mathbf{+5.2}$ & $\mathbf{+16.8}$ & $-0.3$ & $\mathbf{+1.6}$ & $-0.3$ & $\mathbf{+0.5}$ & 83 / 87 / 74\\
random walk + noise & 0.144 / 0.326 & $\mathbf{+49.8}$ & $\mathbf{+40.9}$ & $\mathbf{+5.1}$ & $\mathbf{+6.3}$ & $\mathbf{+1.7}$ & $\mathbf{+1.3}$ & 62 / 39 / 35\\
GARCH(1,1) price & 0.028 / 0.047 & $\mathbf{+18.1}$ & $\mathbf{+30.4}$ & $\mathit{-0.9}$ & $\mathbf{+2.6}$ & $+0.2$ & $\mathbf{+1.4}$ & 74 / 69 / 54\\
\multicolumn{9}{@{}l}{\emph{deterministic pattern}}\\
daily cycle + AR(1) & 0.116 / 0.215 & $\mathbf{+8.6}$ & $\mathbf{+2.8}$ & $\mathbf{+8.3}$ & $\mathbf{+2.1}$ & $\mathbf{+1.7}$ & $\mathbf{+0.7}$ & 93 / 99 / 97\\
linear trend + AR(1) & 0.340 / 0.284 & $\mathit{-17.2}$ & $\mathit{-30.3}$ & $\mathbf{+5.2}$ & $\mathbf{+7.0}$ & $\mathbf{+1.4}$ & $\mathbf{+1.5}$ & 92 / 97 / 93\\
\multicolumn{9}{@{}l}{\emph{regimes and zeros}}\\
two hidden regimes & 0.230 / 0.233 & $\mathbf{+42.8}$ & $\mathbf{+36.1}$ & $-0.4$ & $\mathbf{+4.0}$ & $+0.2$ & $\mathbf{+0.6}$ & 76 / 55 / 44\\
daylight, zero at night & 0.116 / 0.021 & $\mathit{-2.7}$ & $+0.3$ & $\mathit{-3.7}$ & $\mathit{-4.3}$ & $\mathit{-0.8}$ & $\mathit{-0.3}$ & 59 / 72 / 62\\
\bottomrule
\end{tabular}
\end{table*}

\begin{table*}[t]
\caption{As Table~\ref{tab:synth96}, with TimesFM-3 alone and $L=512$ observations of history.}
\label{tab:synthtf512}
\centering\small
\setlength{\tabcolsep}{4.5pt}
\begin{tabular}{@{}lrrrrrrr@{\hspace{8pt}}r@{}}
\toprule
& error of $\rho_h$ & \multicolumn{2}{c}{CRPS of maximum} & \multicolumn{2}{c}{CRPS of total} & \multicolumn{2}{c}{energy score} & coverage of max.\\
\cmidrule(lr){3-4}\cmidrule(lr){5-6}\cmidrule(lr){7-8}
process & \tc{} / history & vs B & vs C & vs B & vs C & vs B & vs C & \tc{} / B / C\\
\midrule
\multicolumn{9}{@{}l}{\emph{stationary}}\\
white noise & 0.043 / 0.040 & $\mathbf{+27.0}$ & $\mathit{-22.0}$ & $-0.7$ & $-0.3$ & $\mathbf{+0.2}$ & $+0.0$ & 97 / 91 / 94\\
AR(1), $\phi=0.5$ & 0.039 / 0.034 & $\mathbf{+26.8}$ & $\mathit{-12.1}$ & $-0.4$ & $-0.2$ & $\mathbf{+0.2}$ & $+0.0$ & 95 / 94 / 94\\
AR(1), $\phi=0.95$ & 0.013 / 0.020 & $\mathbf{+7.3}$ & $\mathbf{+3.3}$ & $+0.1$ & $-0.2$ & $+0.2$ & $+0.0$ & 92 / 96 / 90\\
\multicolumn{9}{@{}l}{\emph{nonstationary}}\\
random walk & 0.009 / 0.017 & $\mathbf{+4.3}$ & $\mathbf{+9.5}$ & $-0.4$ & $-0.1$ & $+0.3$ & $+0.5$ & 90 / 95 / 90\\
random walk, $t_3$ steps & 0.008 / 0.017 & $\mathbf{+6.5}$ & $\mathbf{+11.2}$ & $-0.1$ & $+0.4$ & $+0.2$ & $\mathbf{+0.6}$ & 93 / 96 / 91\\
ARIMA(1,1,0) & 0.002 / 0.010 & $-1.2$ & $-1.6$ & $-0.4$ & $-0.4$ & $-0.5$ & $\mathit{-0.9}$ & 92 / 98 / 94\\
random walk + noise & 0.069 / 0.143 & $\mathbf{+26.2}$ & $\mathbf{+21.6}$ & $\mathit{-2.7}$ & $+0.5$ & $+0.2$ & $\mathbf{+0.3}$ & 70 / 66 / 59\\
GARCH(1,1) price & 0.008 / 0.017 & $\mathbf{+5.0}$ & $\mathbf{+11.0}$ & $\mathit{-1.3}$ & $-0.5$ & $+0.2$ & $\mathbf{+0.8}$ & 87 / 93 / 87\\
\multicolumn{9}{@{}l}{\emph{deterministic pattern}}\\
daily cycle + AR(1) & 0.050 / 0.216 & $\mathbf{+3.9}$ & $\mathbf{+2.5}$ & $\mathbf{+12.7}$ & $\mathbf{+6.9}$ & $\mathbf{+0.8}$ & $\mathbf{+0.4}$ & 93 / 99 / 96\\
linear trend + AR(1) & 0.038 / 0.489 & $\mathbf{+58.6}$ & $\mathbf{+52.3}$ & $\mathbf{+35.1}$ & $\mathbf{+25.6}$ & $\mathbf{+3.6}$ & $\mathbf{+2.2}$ & 94 / 95 / 88\\
\multicolumn{9}{@{}l}{\emph{regimes and zeros}}\\
two hidden regimes & 0.103 / 0.054 & $\mathbf{+46.7}$ & $\mathbf{+32.7}$ & $\mathit{-1.6}$ & $\mathbf{+5.5}$ & $\mathit{-0.3}$ & $\mathbf{+0.2}$ & 92 / 89 / 81\\
daylight, zero at night & 0.092 / 0.029 & $\mathit{-2.3}$ & $+0.0$ & $\mathit{-1.6}$ & $\mathit{-1.8}$ & $-0.2$ & $-0.1$ & 76 / 85 / 79\\
\bottomrule
\end{tabular}
\end{table*}

\begin{table*}[t]
\caption{As Table~\ref{tab:synth96}, with Chronos-2 alone and $L=96$ observations of history.}
\label{tab:synthc96}
\centering\small
\setlength{\tabcolsep}{4.5pt}
\begin{tabular}{@{}lrrrrrrr@{\hspace{8pt}}r@{}}
\toprule
& error of $\rho_h$ & \multicolumn{2}{c}{CRPS of maximum} & \multicolumn{2}{c}{CRPS of total} & \multicolumn{2}{c}{energy score} & coverage of max.\\
\cmidrule(lr){3-4}\cmidrule(lr){5-6}\cmidrule(lr){7-8}
process & \tc{} / history & vs B & vs C & vs B & vs C & vs B & vs C & \tc{} / B / C\\
\midrule
\multicolumn{9}{@{}l}{\emph{stationary}}\\
white noise & 0.170 / 0.085 & $\mathbf{+12.3}$ & $\mathbf{+48.3}$ & $+0.7$ & $\mathbf{+3.4}$ & $\mathbf{+0.2}$ & $\mathbf{+0.9}$ & 97 / 67 / 58\\
AR(1), $\phi=0.5$ & 0.172 / 0.074 & $\mathbf{+35.2}$ & $\mathbf{+54.2}$ & $\mathbf{+3.6}$ & $\mathbf{+4.1}$ & $\mathbf{+0.7}$ & $\mathbf{+1.7}$ & 93 / 59 / 56\\
AR(1), $\phi=0.95$ & 0.034 / 0.053 & $\mathbf{+45.5}$ & $\mathbf{+65.6}$ & $+0.2$ & $+1.2$ & $\mathbf{+2.6}$ & $\mathbf{+5.6}$ & 94 / 79 / 68\\
\multicolumn{9}{@{}l}{\emph{nonstationary}}\\
random walk & 0.022 / 0.051 & $\mathbf{+22.6}$ & $\mathbf{+50.4}$ & $\mathbf{+1.7}$ & $\mathbf{+1.8}$ & $\mathbf{+1.0}$ & $\mathbf{+3.5}$ & 92 / 81 / 69\\
random walk, $t_3$ steps & 0.018 / 0.049 & $\mathbf{+16.6}$ & $\mathbf{+46.6}$ & $\mathbf{+2.9}$ & $\mathbf{+3.6}$ & $+0.5$ & $\mathbf{+2.5}$ & 93 / 82 / 69\\
ARIMA(1,1,0) & 0.010 / 0.015 & $+1.1$ & $\mathbf{+13.1}$ & $+0.5$ & $\mathbf{+2.0}$ & $-0.2$ & $+0.0$ & 94 / 92 / 84\\
random walk + noise & 0.146 / 0.326 & $\mathbf{+33.8}$ & $\mathbf{+61.5}$ & $\mathbf{+8.5}$ & $\mathbf{+7.3}$ & $\mathbf{+1.3}$ & $\mathbf{+3.5}$ & 72 / 37 / 32\\
GARCH(1,1) price & 0.020 / 0.047 & $\mathbf{+24.5}$ & $\mathbf{+54.5}$ & $\mathbf{+2.1}$ & $\mathbf{+2.3}$ & $\mathbf{+1.1}$ & $\mathbf{+3.7}$ & 91 / 78 / 65\\
\multicolumn{9}{@{}l}{\emph{deterministic pattern}}\\
daily cycle + AR(1) & 0.123 / 0.215 & $\mathit{-29.1}$ & $\mathbf{+20.5}$ & $\mathbf{+1.8}$ & $\mathbf{+1.8}$ & $\mathit{-0.5}$ & $\mathbf{+1.7}$ & 94 / 97 / 96\\
linear trend + AR(1) & 0.343 / 0.284 & $\mathbf{+13.9}$ & $\mathbf{+49.0}$ & $\mathbf{+10.4}$ & $\mathbf{+8.2}$ & $\mathbf{+3.2}$ & $\mathbf{+3.6}$ & 100 / 97 / 95\\
\multicolumn{9}{@{}l}{\emph{regimes and zeros}}\\
two hidden regimes & 0.249 / 0.233 & $\mathbf{+21.7}$ & $\mathbf{+59.7}$ & $\mathbf{+1.6}$ & $\mathbf{+4.2}$ & $\mathit{-0.3}$ & $\mathbf{+1.2}$ & 88 / 63 / 51\\
daylight, zero at night & 0.110 / 0.021 & $+1.3$ & $-0.1$ & $\mathit{-5.2}$ & $\mathit{-2.9}$ & $\mathit{-1.5}$ & $\mathit{-0.5}$ & 66 / 66 / 69\\
\bottomrule
\end{tabular}
\end{table*}

\begin{table*}[t]
\caption{As Table~\ref{tab:synth96}, with Chronos-2 alone and $L=512$ observations of history.}
\label{tab:synthc512}
\centering\small
\setlength{\tabcolsep}{4.5pt}
\begin{tabular}{@{}lrrrrrrr@{\hspace{8pt}}r@{}}
\toprule
& error of $\rho_h$ & \multicolumn{2}{c}{CRPS of maximum} & \multicolumn{2}{c}{CRPS of total} & \multicolumn{2}{c}{energy score} & coverage of max.\\
\cmidrule(lr){3-4}\cmidrule(lr){5-6}\cmidrule(lr){7-8}
process & \tc{} / history & vs B & vs C & vs B & vs C & vs B & vs C & \tc{} / B / C\\
\midrule
\multicolumn{9}{@{}l}{\emph{stationary}}\\
white noise & 0.067 / 0.040 & $\mathbf{+25.0}$ & $\mathit{-16.8}$ & $-0.7$ & $-0.5$ & $\mathbf{+0.2}$ & $+0.0$ & 96 / 91 / 93\\
AR(1), $\phi=0.5$ & 0.056 / 0.034 & $\mathbf{+13.5}$ & $\mathit{-18.3}$ & $-0.7$ & $-0.4$ & $+0.1$ & $-0.1$ & 94 / 95 / 93\\
AR(1), $\phi=0.95$ & 0.024 / 0.020 & $\mathbf{+29.2}$ & $\mathbf{+32.7}$ & $\mathit{-1.7}$ & $\mathit{-2.5}$ & $\mathbf{+1.5}$ & $\mathbf{+1.4}$ & 96 / 92 / 89\\
\multicolumn{9}{@{}l}{\emph{nonstationary}}\\
random walk & 0.004 / 0.017 & $\mathbf{+5.7}$ & $\mathbf{+12.9}$ & $-0.1$ & $+0.2$ & $+0.2$ & $\mathbf{+0.7}$ & 96 / 97 / 95\\
random walk, $t_3$ steps & 0.008 / 0.017 & $+3.3$ & $\mathbf{+10.7}$ & $+0.2$ & $+0.5$ & $-0.1$ & $\mathbf{+0.7}$ & 96 / 97 / 96\\
ARIMA(1,1,0) & 0.003 / 0.010 & $+0.3$ & $+0.1$ & $+0.4$ & $+0.5$ & $-0.5$ & $\mathit{-0.9}$ & 91 / 95 / 94\\
random walk + noise & 0.075 / 0.143 & $\mathbf{+21.3}$ & $\mathbf{+28.0}$ & $\mathit{-0.8}$ & $\mathbf{+1.1}$ & $+0.1$ & $\mathbf{+0.6}$ & 72 / 66 / 59\\
GARCH(1,1) price & 0.007 / 0.017 & $\mathbf{+6.2}$ & $\mathbf{+15.6}$ & $+0.0$ & $+0.2$ & $+0.5$ & $\mathbf{+1.3}$ & 94 / 99 / 95\\
\multicolumn{9}{@{}l}{\emph{deterministic pattern}}\\
daily cycle + AR(1) & 0.052 / 0.216 & $\mathbf{+4.8}$ & $\mathbf{+3.7}$ & $\mathbf{+10.6}$ & $\mathbf{+5.9}$ & $\mathbf{+0.6}$ & $\mathbf{+0.3}$ & 96 / 99 / 97\\
linear trend + AR(1) & 0.121 / 0.489 & $\mathbf{+45.0}$ & $\mathbf{+33.6}$ & $\mathbf{+25.7}$ & $\mathbf{+24.0}$ & $\mathit{-2.3}$ & $\mathit{-1.5}$ & 99 / 98 / 100\\
\multicolumn{9}{@{}l}{\emph{regimes and zeros}}\\
two hidden regimes & 0.188 / 0.054 & $\mathbf{+27.4}$ & $\mathbf{+4.6}$ & $\mathit{-2.9}$ & $\mathbf{+3.9}$ & $\mathit{-0.7}$ & $+0.0$ & 87 / 91 / 86\\
daylight, zero at night & 0.111 / 0.029 & $\mathbf{+2.6}$ & $+0.4$ & $\mathit{-3.9}$ & $\mathit{-2.9}$ & $\mathit{-0.7}$ & $\mathit{-0.5}$ & 72 / 75 / 76\\
\bottomrule
\end{tabular}
\end{table*}

\section{Controls, reliability and rollout}\label{app:extra}
\paragraph{Further decision controls.} A recent-window AR(1) target with \tc's sampler uses the last $\max(2H,64)$ points; at $L=511$ it is 2.2 [0.4, 4.2] pp behind \tc{} in coverage of the maximum and 7.0 [1.7, 13.0] log points behind on the exceedance Brier score. Rescaling the increment widths so that $d_1=s_1$, which removes the first-step incoherence of the two queries, lowers coverage of the maximum by 1.3 [0.4, 2.2] pp at $L=96$ and 2.7 [1.1, 4.5] at $L=511$; the other decisions are unchanged within noise at $L=96$ and worse at $L=511$.

\paragraph{Same origins in detail.} The panel's windows change with $L$, so we re-forecast the 39 panel cells with $L=2048$ (28 sources, 4{,}272 windows) from their last 96, 511 and 2048 points (Table~\ref{tab:trunc}). At the same origins, the gain on the maximum over Baron falls from 38.0 [25.6, 50.7] log points at 96 points to 9.4 at 511 and 4.4 at 2048. The decline with context is therefore a property of history length, not of the windows.

\paragraph{Controls on fps-bench in detail.} The effect of the query holds across architectures: replacing the forecast increment widths by one historical width lowers FPS by 0.008--0.011 on TimesFM-3, Chronos-2, Timestral, Chronos-Bolt and TiRex (Table~\ref{tab:width}). \tc{} also beats an AR(1) target fitted to the last $\max(2H,64)$ points by 0.003--0.007, and a seasonal-phase historical width by 0.004--0.006 (Table~\ref{tab:ctrl}). Correlations estimated from the model's own backtest errors inside the context also do worse (TimesFM-3 backtests use a simpler adapter). The best backtest variant puts backtest increment widths into identity~\eqref{eq:rho}; it is still 0.004--0.006 behind \tc. The simplest variant, one correlation per series from four blocks, is 0.005--0.008 behind. On the 27 long-history tasks where long backtests are used, the variants with 4 to 32 blocks are 0.014--0.016 behind. More blocks, per-step profiles or shrinkage towards the historical correlation do not close the gap (see Backtest-error copula below). Two further controls replace the current increment widths. Widths from the previous evaluation window of the same series (an earlier origin, so deployable as a cache), rescaled by the ratio of level widths, are 0.0027, 0.0007 and 0.0020 FPS behind the current query on the 86 tasks with more than one window, where the first window of each series still uses its own query. Widths from the next window (a later origin; Table~\ref{tab:ladder}) are 0.001--0.004 behind, and widths from another item or channel 0.007--0.010. The query thus supplies mostly a series-specific profile of increment spread along the horizon, plus a smaller part specific to the origin.

\paragraph{Calibration of the marginals.} All completions stay below nominal coverage for the maximum and the total, although the marginals are close to calibrated: at $L=96$ the 95\% interval of the paths at each step contains the outcome at 94.5\% of steps.

\paragraph{Longer histories, Schaake shuffle and increments.} With the 512-path setup of Table~\ref{tab:decisions}, at $L=2048$ (39 cells) \tc{} is ahead of Baron on the exceedance Brier scores by 8.0 [2.0, 15.3] (99th percentile) and 8.5 [1.1, 17.2] log points (90th); at $L=8096$ (13 cells, 459 windows) no difference on exceedances is significant (Table~\ref{tab:declong}). A Schaake shuffle that orders the values by the ranks of the last 512 historical 96-step windows of the context has the worst exceedance Brier scores and the widest intervals at $L\ge511$ and covers the total 9.6--12.4 pp less often than \tc{} (Table~\ref{tab:declong}). The increments of \tc's paths have the spread the second query forecasts (median ratio 0.96--0.97) and follow its profile along the horizon (Spearman 0.74--0.85; historical copulas 0.71--0.72 at $L=96$ and 0.34--0.47 at longer histories), and their 90\% intervals contain the realized increments in 88--92\% of steps.

\begin{table}[H]
\caption{Decisions at long histories, as Table~\ref{tab:decisions} (512 paths per window; Schaake: values ordered by the ranks of the last 512 historical 96-step windows of the context).}
\label{tab:declong}
\centering\small
\setlength{\tabcolsep}{5pt}
\begin{tabular}{@{}lrrrrr@{}}
\toprule
& Baron & Baron$+t_8$ & Choi & Schaake & \tc\\
\midrule
\multicolumn{6}{@{}l}{\emph{$L=2048$: 39 cells, 28 sources, 4{,}272 windows}}\\
coverage, maximum (\%) & 90 & \textbf{91} & 90 & 91 & 90\\
coverage, total (\%) & 89 & 89 & 89 & \textbf{80} & 89\\
peak within 2 steps (\%) & 32.4 & 32.2 & 32.0 & 31.9 & 32.4\\
exceedance 99th pct., Brier & $\mathbf{+8.0}$ & $\mathbf{+5.2}$ & $\mathbf{+10.9}$ & $\mathbf{+24.8}$ & 0\\
exceedance 90th pct., Brier & $\mathbf{+8.5}$ & $\mathbf{+8.0}$ & $\mathbf{+10.7}$ & $\mathbf{+37.8}$ & 0\\
width of max interval & $\mathbf{+9.9}$ & $\mathbf{+6.6}$ & $\mathbf{+9.9}$ & $\mathbf{+23.5}$ & 0.0\\
warning, cost & $-0.4$ & $-0.8$ & $+0.4$ & $\mathbf{+89.6}$ & 0\\
order for the total, cost & $+0.1$ & $-0.1$ & $+0.0$ & $+2.5$ & 0\\
\midrule
\multicolumn{6}{@{}l}{\emph{$L=8096$: 13 cells, 11 sources, 459 windows}}\\
coverage, maximum (\%) & 93 & \textbf{95} & 93 & 91 & 93\\
coverage, total (\%) & 92 & 92 & 92 & \textbf{83} & 93\\
peak within 2 steps (\%) & 32.5 & 32.3 & 31.4 & 31.6 & 33.0\\
exceedance 99th pct., Brier & $+3.6$ & $+0.4$ & $+7.0$ & $\mathbf{+36.8}$ & 0\\
exceedance 90th pct., Brier & $-3.6$ & $-3.9$ & $-5.4$ & $+2.2$ & 0\\
width of max interval & $\mathbf{+10.7}$ & $\mathbf{+8.5}$ & $\mathbf{+10.5}$ & $\mathbf{+25.0}$ & 0.0\\
warning, cost & $+0.8$ & $+2.7$ & $+0.6$ & $+4.1$ & 0\\
order for the total, cost & $-4.1$ & $\mathbf{-4.1}$ & $-3.7$ & $-3.9$ & 0\\
\bottomrule
\end{tabular}
\end{table}

\paragraph{Decisions on the first stage and with the previous query.} On the first stage of the panel (11 sources, 31 cells at $L=96$), \tc{} gains 9.8 pp of coverage of the maximum and 33.8 log points of exceedance Brier score against Baron. With the previous window's query, on the windows that have one, coverage is 1.5 [$-0.7$, 3.4] pp lower and the exceedance Brier score 6.8 [2.7, 11.3] log points worse than with the current query.

\paragraph{Decisions with 64 paths.} With the 64 paths of Table~\ref{tab:copulas}, coverage of the maximum at $L=96$ is 26\% (independent steps), 78\% (Baron), 71\% (Choi) and 88\% (\tc); the exceedance Brier score of Baron and Choi is 20.2 and 29.5 log points worse than \tc, and the order cost 4.5 and 5.4 lower. The conclusions of Appendix~\ref{app:decisions} do not depend on the number of paths.

\paragraph{Backtest-error copula.} For every window we re-forecast the $K$ $H$-step blocks that end at $T$, $T-H$, \dots, $T-(K-1)H$ with the same backbone (Chronos-2; for the ensemble the average of the Chronos-2 and Timestral backtests; for TimesFM-3 single-series calls without the covariates and symmetric averaging of the main run, so its backtest rows are only indicative) and standardize the errors as $(y-\text{median})/s_h$. Windows whose history does not allow $K$ blocks keep the historical target; where only some blocks are available, the correlation uses the finite ones. Variants: one Pearson correlation of adjacent standardized errors per series (bt$K$); a correlation per step $h$ pooled over blocks and series (btp); the backtest increment widths, rescaled to the current level widths, in identity~\eqref{eq:rho} (btd); and shrinkage $\alpha\rho_{\text{bt}}+(1-\alpha)\rho_{\text{hist}}$ with $\alpha\in\{0.25,0.5,0.75\}$. All use \tc's sampler. On all 94 tasks \tc{} is ahead of bt4 by 0.0083 [0.0039, 0.0124] (Chronos-2), 0.0083 [0.0040, 0.0122] (ensemble) and 0.0051 [0.0027, 0.0080] (TimesFM-3), and ahead of the best variant on each backbone (btd4: 0.0058, 0.0060, 0.0042; all intervals above zero). On the 27 tasks (11 source groups) where bt32 differs from the historical target, that is, where long backtests are actually used, \tc{} is ahead of bt4, bt8, bt16 and bt32 by 0.0159, 0.0142, 0.0143 and 0.0152 (Chronos-2), of btd32 by 0.0131 and of the shrunk targets by 0.0079, 0.0103 and 0.0126; the ensemble gives the same ordering. The backtest target improves neither with more blocks nor with more weight: the best shrinkage is the smallest weight on the backtest. The model's own past errors are a worse guide to the dependence of its current forecast than the second query.

\paragraph{Tails and number of paths.} Exponential IQF tails instead of linear ones change \tc{} by at most 0.001. With 128 paths instead of 32, every FPS on Chronos-2 rises by about 0.009 (the energy score rewards larger ensembles), and the difference against the AR(1) copula stays 0.0112, as with 32 paths.

\begin{table}[H]
\caption{Controls on fps-bench at common marginal quantile knots (94 tasks, 32 iid paths). FPS of \tc{} and its gain over each alternative with 95\% source-group intervals. The first four rows use the \tc{} sampler with another target (backtest rows: Chronos-2 only, see the text); the others are training-free completions: Baron with IQF tails, the univariate variant of Choi, Choi with a fixed correlation, and independent steps. TimesFM-3 as in Table~\ref{tab:fps}.}
\label{tab:ctrl}
\centering\small
\setlength{\tabcolsep}{5pt}
\begin{tabular}{@{}lrrr@{}}
\toprule
& Chronos-2 & TimesFM-3 & Ensemble\\
\midrule
\tc{} & 0.5313 & 0.5530 & 0.5374\\
\midrule
\multicolumn{4}{@{}l}{\emph{gain of \tc{} over:}}\\
recent-window AR(1), same sampler & $+.007$ \ci{$+.003$}{$+.010$} & $+.003$ \ci{$+.002$}{$+.005$} & $+.007$ \ci{$+.003$}{$+.011$}\\
backtest errors, one per series & $+.008$ \ci{$+.004$}{$+.013$} & -- & --\\
backtest errors, profile over $h$ & $+.007$ \ci{$+.002$}{$+.012$} & -- & --\\
seasonal width, same sampler & $+.004$ \ci{$+.001$}{$+.008$} & $+.006$ \ci{$+.004$}{$+.010$} & $+.004$ \ci{$-.001$}{$+.009$}\\
Choi fixed $\rho=0.9$ & $+.021$ \ci{$+.012$}{$+.031$} & $+.018$ \ci{$+.012$}{$+.028$} & $+.024$ \ci{$+.015$}{$+.036$}\\
Baron / Shuffler (AR(1), IQF) & $+.011$ \ci{$+.007$}{$+.015$} & $+.010$ \ci{$+.007$}{$+.014$} & $+.013$ \ci{$+.008$}{$+.018$}\\
Choi (history ranks) & $+.013$ \ci{$+.006$}{$+.019$} & $+.005$ \ci{$+.003$}{$+.008$} & $+.014$ \ci{$+.007$}{$+.021$}\\
independent steps & $+.095$ \ci{$+.071$}{$+.120$} & $+.070$ \ci{$+.050$}{$+.093$} & $+.103$ \ci{$+.077$}{$+.130$}\\
\bottomrule
\end{tabular}
\end{table}

\paragraph{Reliability.} Figure~\ref{fig:rel} compares each predicted adjacent correlation with the realized correlation of standardized errors. For positive predictions, 87\% of all pairs, \tc{} is close to the diagonal (0.45$\to$0.62, 0.65$\to$0.73, 0.85$\to$0.87, 0.97$\to$0.96). Negative predictions (13\% of pairs) are not realized outside returns and price changes: their realized correlation is 0.17--0.44, highest at the floor of $-0.99$, and the mean squared standardized error there is 3.3 against 1.8 near zero, so the level forecasts of these pairs are too narrow; setting them to zero changes FPS by at most $+0.0007$. Within each stratum of historical autocorrelation the realized correlation still rises with a positive \tc{} prediction (right panel), so the prediction discriminates beyond the historical lag-one autocorrelation. Pooling standardized errors across origins can also mix variation of conditional biases and scales within a bin, so the figure does not validate origin-specific correlations. For a jointly Gaussian pair the population width-based target equals the Pearson correlation; Gaussian marginals alone do not suffice, since the difference of two Gaussian variables need not be Gaussian. On synthetic pairs the target is within $\pm0.04$ of the Pearson correlation at $\rho\ge0.8$ for Student, log-normal and skewed marginals, and biased downwards at low correlations (Appendix~\ref{app:sampler}).

\paragraph{Autoregressive rollout.} A frozen model can also generate paths natively, by sampling one value per step from its quantiles and appending it to the context. On the timing sample of Appendix~\ref{app:cost} (94 tasks, 1{,}216 series, $L=96$), Chronos-2 rolled out this way scores 0.396 FPS, no better than independent steps (0.397) and far below Chronos-2 with \tc{} (earlier sampler) in the same run (0.501; the separately timed run of Table~\ref{tab:cost} gives 0.499), and it is about 50 times slower. Rollout reproduces the shape of increments (DES 17\% better than independent steps) but its errors accumulate with the horizon.

\section{Copula comparison at fixed origins, fixed datasets and other cohorts}\label{app:copulas}
\begin{table}[H]
\caption{Same forecast origins at truncated contexts, post-release panel: the 39 cells (28 sources, 4{,}272 windows) with $L=2048$ re-forecast from their last 96, 511 and 2048 points (ensemble, same random numbers). Log points, positive favors \tc; 95\% source intervals.}
\label{tab:trunc}
\centering\footnotesize
\setlength{\tabcolsep}{2.4pt}
\resizebox{\columnwidth}{!}{%
\begin{tabular}{@{}llrrr@{}}
\toprule
score & comparison & $L=96$ & $L=511$ & $L=2048$\\
\midrule
CRPS max & \tc{} vs Baron & $+38.0$ \ci{$+25.6$}{$+50.7$} & $+9.4$ \ci{$+3.7$}{$+16.5$} & $+4.4$ \ci{$+0.4$}{$+9.0$}\\
VS & \tc{} vs Baron & $+12.5$ \ci{$+6.8$}{$+20.5$} & $+4.5$ \ci{$+0.3$}{$+10.7$} & $+2.6$ \ci{$-1.1$}{$+7.9$}\\
ES & \tc{} vs Baron & $+2.8$ \ci{$+1.4$}{$+4.6$} & $+0.5$ \ci{$-0.1$}{$+1.2$} & $+0.1$ \ci{$-0.3$}{$+0.5$}\\
\bottomrule
\end{tabular}}
\end{table}

\paragraph{Same datasets across contexts.} The cells of Table~\ref{tab:copulas} change with $L$: 32 sources at $L=96$, 11 at $L=8096$. On the 37 datasets (26 sources) present at $L=96$, 511 and 2048, \tc{} improves the CRPS of the maximum over the AR(1) copula by 31.5 [22.1, 41.4], 8.3 [4.5, 12.7] and 4.7 [0.5, 9.7] log points. In ES the gain over the AR(1) copula is 2.0, 0.5 and 0.1. Windows differ across $L$ here; Table~\ref{tab:trunc} fixes the origins.
\begin{table}[H]
\caption{Loss reduction of \tc{} against Baron and Choi in log points (ES, VS and CRPS of the maximum; positive: \tc{} is better; bold: 95\% source interval excludes zero), October 2026 cohort (top) and, in October--November 2024 (targets ending before 1 December), the 12 sources of the October cohort with data in 2024 (bottom); at $L=8096$ the 2024 cohort has five sources and reverses on the maximum.}
\centering\footnotesize
\setlength{\tabcolsep}{3.6pt}
\begin{tabular}{@{}lr|rrr|rrr@{}}
\toprule
\csname @@input\endcsname copula_head.tex
\midrule
\multicolumn{8}{@{}l}{\emph{October 2026}}\\
\csname @@input\endcsname copula_oct_rows.tex
\midrule
\multicolumn{8}{@{}l}{\emph{Same series, 2024}}\\
\csname @@input\endcsname copula_y24_rows.tex
\bottomrule
\end{tabular}
\end{table}

\section{fps-bench: one change at a time and components}\label{app:components}
\begin{table}[H]
\caption{From Baron's copula to \tc{} on fps-bench, one change per row: FPS and, in parentheses, the change from the row above. Bottom: alternative targets with the same quantiles. The final two rows omit the 8 tasks where the borrowed query always falls back to the current one (86 tasks each; in parentheses, the paired difference from \tc{} on the same tasks, whose FPS there is 0.5314, 0.5551 and 0.5384 for the neighboring window and 0.5283, 0.5489 and 0.5374 for the other item); the neighboring window is the next origin, or the previous one at the last window.}
\label{tab:ladder}
\centering\small
\setlength{\tabcolsep}{6pt}
\begin{tabular}{@{}lrrr@{}}
\toprule
& Chronos-2 & TimesFM-3 & Ensemble\\
\midrule
historical AR(1), IQF tails (Baron) & 0.5201 & 0.5430 & 0.5241\\
our marginal map (linear tails, normal scores) & 0.5184 ($-$.002) & 0.5462 ($+$.003) & 0.5220 ($-$.002)\\
$+$ shared $t_8$ scale & 0.5238 ($+$.005) & 0.5478 ($+$.002) & 0.5289 ($+$.007)\\
$+$ calibration $\kappa$ and second-query target (\tc) & 0.5313 ($+$.008) & 0.5530 ($+$.005) & 0.5374 ($+$.009)\\
\midrule
recent-window AR(1), $\kappa$ + $t_8$ & 0.5244 & 0.5497 & 0.5303\\
\tc{} without $t_8$ ($\nu=\infty$) & 0.5265 & 0.5512 & 0.5317\\
\tc{} with IQF tails & 0.5312 & 0.5521 & 0.5370\\
\tc{} with $\nu=4$ & 0.5320 & 0.5528 & 0.5383\\
\tc{} with $\nu=16$ & 0.5295 & 0.5526 & 0.5353\\
2nd query from a neighboring window & 0.5276 ($-$.004) & 0.5540 ($-$.001) & 0.5358 ($-$.003)\\
2nd query from another item/channel & 0.5181 ($-$.010) & 0.5424 ($-$.007) & 0.5274 ($-$.010)\\
\bottomrule
\end{tabular}
\end{table}

\begin{table}[H]
\caption{fps-bench components (94 tasks, 32 iid paths). Skill $=1-$ geometric-mean loss ratio to seasonal naive. \tc{} with the sampler of Section~\ref{sec:sampler}; FPS is one minus the geometric mean of the loss ratios over all six components and tasks, so it is not the mean of the component skills.}
\label{tab:components}
\centering\small
\begin{tabular}{@{}lrrrrr@{}}
\toprule
Skill & ensemble + \tc{} & TimesFM-3 + \tc{} & PathFM-126M & PathFM-300M & TimesFM-3 $-$ 300M\\
\midrule
ES & 0.487 & 0.503 & 0.483 & 0.487 & $+0.016$\\
DES & 0.455 & 0.461 & 0.446 & 0.443 & $+0.018$\\
VS & 0.613 & 0.628 & 0.616 & 0.617 & $+0.012$\\
CRPS sum & 0.538 & 0.559 & 0.529 & 0.536 & $+0.023$\\
CRPS max & 0.500 & 0.512 & 0.510 & 0.516 & $-0.004$\\
CRPS first passage & 0.608 & 0.627 & 0.592 & 0.595 & $+0.032$\\
\midrule
FPS & 0.5374 & 0.5530 & 0.5330 & 0.5362 & $+0.0168$\\
\bottomrule
\end{tabular}
\end{table}

Against Baron's AR(1)/IQF completion, the mean log loss ratio of \tc{} improves by 0.3\% in ES, 1.3--1.8\% in DES, 2.1--2.4\% in VS, 0.3--0.9\% in sum CRPS, 5.0--6.8\% in maximum CRPS and 3.4--5.0\% in first-passage CRPS on Chronos-2, TimesFM-3 and the ensemble.

\section{Sampler ablation}\label{app:sampler}
\begin{table}[H]\centering\small
\caption{Sampler ablation on identical forecasts and calibrated edges; FPS on 94 fps-bench tasks, four seeds, 32 iid paths. The row ``single $t_8$, common scale'' is the sampler of Section~\ref{sec:sampler}. TimesFM-3 is called on single channels without covariates, as in our first runs; Table~\ref{tab:fps} uses the benchmark adapter (0.553).}
\begin{tabular}{@{}lrrr@{}}\toprule
Completion & Chronos-2 & TimesFM-3 (single channels) & Timestral\\\midrule
\csname @@input\endcsname sampler_rows.tex
\bottomrule\end{tabular}
\end{table}
Our earlier sampler mixed two persistence branches per path, with latent coefficients $r(2-|r|)$ and $r|r|$ chosen with equal probability; this keeps the adjacent correlation $r$ but adds memory at longer lags. We call it the persistence-mixture sampler. With the earlier sampler, in nine prespecified tests (three models $\times$ sum, maximum, Brier) of the $t_8$ scale against the Gaussian chain, only CRPS of the maximum survives Holm correction: $-3.4\%$ for Chronos-2 and $-4.0\%$ for Timestral. Removing the persistence mixture changes FPS by $-0.0007$, $-0.0002$ and $-0.0012$ for Chronos-2, TimesFM-3 (single channels) and Timestral in the four-seed ablation above, and by $-0.0017$, $-0.0009$ and $-0.0003$ for the ensemble, Chronos-2 and TimesFM-3 (adapter) in single-seed paired runs; every interval includes zero. With the sampler of Section~\ref{sec:sampler}, dropping the shared scale ($\nu=\infty$) lowers FPS by 0.002--0.006 and the skill for the maximum by 0.006--0.018; $\nu=4$ and $\nu=8$ do not differ, and $\nu=16$ is 0.0004--0.0021 lower (Table~\ref{tab:ladder}; single seed, Chronos-2, TimesFM-3 and the ensemble). With 4{,}000 paths per edge, the shared scale raises the achieved output correlation by 0.01--0.02 at targets between 0.3 and 0.8, and about 5\% of edges miss their target by more than 0.1, nearly all of them negative or unattainable targets.

\paragraph{Coherence of the two queries.} Because $Y_0=x_T$ is known, $\Var(Y_1-Y_0)=\Var Y_1$, so the first increment width should equal the first level width. Over 235{,}000 fps-bench series the ratio $\lambda=s_1/d_1$ has quantiles 0.47, 0.69, 0.83, 1.03 and 2.18 (5th to 95th percentile) for Chronos-2 and median 0.89 for TimesFM-3: the difference query inflates spreads, as expected when the differenced context omits the initial level. Raw targets below $-1$ occur for 5.1\% of edges and above $1$ for 2.5\% (Chronos-2; TimesFM-3: 3.9\% and 1.6\%). Rescaling $d_h\leftarrow\lambda d_h$ reduces these to 2.2\% and 2.2\% (TimesFM-3: 1.7\% and 1.4\%), but changes FPS by $-0.0021$, $-0.0008$ and $+0.0003$ (Chronos-2, TimesFM-3, ensemble), all within noise, so we keep the uncorrected target. For constant $r$ the persistence mixture's latent correlation at lag $k$ is $\tfrac12[(r(2-|r|))^k+(r|r|)^k]$ instead of $r^k$ (0.028 against 0.001 at $k=10$ for $r=0.5$), memory that two queries do not identify. On synthetic pairs with 400{,}000 draws, the width-based target \eqref{eq:rho} equals the Pearson correlation within 0.001 for jointly Gaussian pairs; for Student-$t_3$, log-normal and skewed marginals it is within 0.04 at $\rho\ge0.8$ and biased downwards by up to 0.12 at $\rho\le0.5$; with 5\% outliers it tracks the latent rather than the Pearson correlation.

\section{PathFM on the post-release panel and other cohorts}\label{app:single}
\begin{table}[H]
\caption{\tc{} (ensemble) against native PathFM-300M: how much lower the loss of \tc{} is, in percent (positive: \tc{} is better), with 95\% intervals for ES. Max: CRPS of the path maximum; step: mean CRPS of the single steps. October and 2024: replication cohorts of the panel's sources; archive: targets before the cutoff (309 cells, 56 sources; at $L=8096$ only three sources). Post-release counts each forecast origin once; 2024 targets end before 1 December. Bold: the 95\% source interval excludes zero.}
\label{tab:pathfm}
\centering\small
\setlength{\tabcolsep}{1.5pt}
\begin{tabular}{@{}lrrrrrr@{}}
\toprule
& \multicolumn{3}{c}{post-release} & October & 2024 & archive\\
\cmidrule(lr){2-4}
$L$ & ES & Max & step & ES & ES & ES\\
\midrule
96 & $\mathbf{+4.8}$ \ci{$+0.7$}{$+9.6$} & $+1.8$ & $+4.7$ & $+1.1$ & $\mathbf{+7.0}$ & $+0.6$\\
511 & $\mathbf{+3.7}$ \ci{$+2.0$}{$+5.4$} & $+4.4$ & $+4.1$ & $\mathbf{+3.0}$ & $\mathbf{+3.2}$ & $-2.6$\\
2048 & $+1.1$ \ci{$-0.7$}{$+2.8$} & $+2.3$ & $+1.4$ & $+1.3$ & $-0.5$ & $\mathbf{-4.6}$\\
8096 & $+2.6$ \ci{$-2.1$}{$+7.9$} & $+1.3$ & $+3.4$ & $-1.5$ & $\mathbf{+4.6}$ & $\mathbf{+5.3}$\\
$\ge511$ & $\mathbf{+2.6}$ \ci{$+1.0$}{$+4.0$} & $+3.7$ & $+2.8$ & $\mathbf{+2.2}$ & $\mathbf{+2.0}$ & $\mathbf{-3.5}$\\
\bottomrule
\end{tabular}
\end{table}

\begin{table}[H]
\caption{Post-release panel (targets after 30 October 2026), \tc{} on one backbone against native PathFM on identical windows. Loss reduction in log points, positive favors \tc, 95\% source intervals. All rows use the earlier persistence-mixture sampler (Appendix~\ref{app:sampler}), which is why the ensemble row differs from Table~\ref{tab:pathfm} (final sampler, $+2.6$). Each forecast origin counted once.}
\centering\small\setlength{\tabcolsep}{2pt}
\begin{tabular}{@{}llrrrr@{}}
\toprule
$L$ & Method & ES & VS & CRPS sum & step CRPS\\
\midrule
96 & Chronos-2 vs PathFM-300M & $+1.5$ \ci{$-2.1$}{$+6.5$} & $+2.1$ \ci{$-4.0$}{$+10.1$} & $-0.7$ \ci{$-5.3$}{$+4.9$} & $+0.6$ \ci{$-2.6$}{$+5.2$}\\
 & Timestral vs PathFM-300M & $+3.3$ \ci{$-3.2$}{$+9.9$} & $+1.2$ \ci{$-8.4$}{$+10.9$} & $-0.6$ \ci{$-8.7$}{$+7.1$} & $+3.0$ \ci{$-3.8$}{$+9.5$}\\
511 & Chronos-2 vs PathFM-300M & $-0.5$ \ci{$-2.4$}{$+1.3$} & $-1.3$ \ci{$-3.7$}{$+1.1$} & $-1.1$ \ci{$-3.7$}{$+1.6$} & $-0.5$ \ci{$-2.5$}{$+1.3$}\\
 & Timestral vs PathFM-300M & $+3.8$ \ci{$+1.7$}{$+6.0$} & $+2.7$ \ci{$-0.1$}{$+5.8$} & $+6.2$ \ci{$+2.3$}{$+10.3$} & $+4.4$ \ci{$+2.1$}{$+6.8$}\\
2048 & Chronos-2 vs PathFM-300M & $-2.4$ \ci{$-4.3$}{$-0.5$} & $-5.9$ \ci{$-8.6$}{$-3.4$} & $-3.0$ \ci{$-5.5$}{$-0.4$} & $-2.5$ \ci{$-4.6$}{$-0.4$}\\
 & Timestral vs PathFM-300M & $+2.7$ \ci{$+0.5$}{$+4.7$} & $-1.0$ \ci{$-3.6$}{$+1.6$} & $+3.3$ \ci{$-0.9$}{$+6.9$} & $+3.3$ \ci{$+0.6$}{$+5.7$}\\
8096 & Chronos-2 vs PathFM-300M & $-4.0$ \ci{$-9.0$}{$+0.6$} & $-7.3$ \ci{$-15.4$}{$-0.4$} & $-4.9$ \ci{$-10.5$}{$+0.9$} & $-3.7$ \ci{$-7.8$}{$+0.7$}\\
 & Timestral vs PathFM-300M & $+9.9$ \ci{$+5.6$}{$+14.7$} & $+9.0$ \ci{$+1.0$}{$+18.3$} & $+15.5$ \ci{$+9.8$}{$+21.4$} & $+11.7$ \ci{$+7.2$}{$+16.8$}\\
\midrule
$\ge511$ & Chronos-2 vs PathFM-300M & $-1.5$ \ci{$-3.1$}{$0.0$} & $-3.7$ \ci{$-6.3$}{$-1.2$} & $-2.4$ \ci{$-4.4$}{$-0.3$} & $-1.7$ \ci{$-3.4$}{$0.0$}\\
 & Chronos-2 vs PathFM-126M & $-0.6$ \ci{$-1.9$}{$+0.7$} & $-2.5$ \ci{$-4.9$}{$-0.1$} & $-1.1$ \ci{$-3.4$}{$+1.6$} & $-0.7$ \ci{$-2.1$}{$+0.8$}\\
 & Timestral vs PathFM-300M & $+3.8$ \ci{$+1.9$}{$+5.7$} & $+1.4$ \ci{$-1.3$}{$+4.3$} & $+5.9$ \ci{$+2.2$}{$+9.7$} & $+4.4$ \ci{$+2.3$}{$+6.6$}\\
 & Ensemble vs PathFM-300M & $+3.0$ \ci{$+1.5$}{$+4.4$} & $+1.0$ \ci{$-1.3$}{$+3.4$} & $+4.0$ \ci{$+1.4$}{$+6.7$} & $+3.4$ \ci{$+1.8$}{$+5.0$}\\
\bottomrule
\end{tabular}
\end{table}
\paragraph{By stage of construction.} At $L\ge511$ the ensemble's ES lead over PathFM-300M (final sampler) is $+0.1$ [$-1.9$, 2.1] log points on stage 1 (53 cells; 10 of its 11 sources, as Kraken FX has only $L=96$; collected before any comparison with PathFM on post-release data), $+2.1$ [0.1, 4.2] on stage 2 and $+4.5$ [1.9, 6.8] on stage 3. On stage 1 Chronos-2 alone (earlier sampler) is behind ($-3.8$ [$-6.3$, $-1.7$]) and Timestral alone level ($+0.9$ [$-2.1$, 4.0]), so on the first stage \tc{} and PathFM are level, and the lead in Table~\ref{tab:pathfm} comes from the later stages.

\section{Order exchange}\label{app:order}
\begin{table}[H]
\caption{Order exchange at common marginals, 95\% source intervals. Top (earlier persistence-mixture sampler, Appendix~\ref{app:sampler}; post-release rows before removing repeated windows): loss change in log points when \tc's values get PathFM-300M's order; negative means PathFM's order helps; --: not recorded. Bottom (final sampler, PathFM seed 1, the 87--88 tasks with both PathFM seeds): FPS change when one generator's values get the other's order; ties broken by a stable sort.}
\label{tab:rank}
\centering\small
\setlength{\tabcolsep}{4pt}
\begin{tabular}{@{}lrrrr@{}}
\toprule
Panel & ES & VS & CRPS sum & CRPS max\\
\midrule
post-release, $L=96$ (52 cells) & $+0.3$ \ci{$-0.1$}{$+0.8$} & $+0.6$ \ci{$-1.0$}{$+2.3$} & $+0.2$ \ci{$-0.8$}{$+1.6$} & $+9.8$ \ci{$+5.3$}{$+15.3$}\\
post-release, $L\ge511$ (99) & $-0.2$ \ci{$-0.5$}{$+0.1$} & $-1.1$ \ci{$-3.3$}{$+1.3$} & $-0.6$ \ci{$-1.3$}{$0.0$} & $+3.0$ \ci{$+0.1$}{$+5.9$}\\
archive, $L=96$ (51) & $-0.3$ \ci{$-0.6$}{$-0.1$} & $-1.0$ \ci{$-2.7$}{$+0.7$} & $-0.4$ \ci{$-1.8$}{$+1.1$} & --\\
archive, $L=2048$ (28) & $-0.5$ \ci{$-0.8$}{$-0.2$} & $-0.2$ \ci{$-1.4$}{$+0.8$} & $-2.5$ \ci{$-4.4$}{$-0.9$} & --\\
GIFT-Eval, long horizons (73) & $-1.1$ \ci{$-1.7$}{$-0.6$} & $-3.3$ \ci{$-5.6$}{$-1.1$} & $-1.2$ \ci{$-4.8$}{$+2.8$} & $-15.7$ \ci{$-28.1$}{$-6.3$}\\
\midrule
\emph{fps-bench, $\Delta$FPS} & Chronos-2 & TimesFM-3 & ensemble & \\
PathFM order, fresh draws of $Q_h$ & $-.008$ \ci{$-.015$}{$-.002$} & $-.005$ \ci{$-.010$}{$+.001$} & $-.011$ \ci{$-.018$}{$-.003$} & \\
\tc{} order, PathFM's values & $-.019$ \ci{$-.028$}{$-.012$} & $-.020$ \ci{$-.033$}{$-.013$} & $-.017$ \ci{$-.027$}{$-.011$} & \\
\bottomrule
\end{tabular}
\end{table}

On the post-release and archive panels (top, first four rows) PathFM's order changes the ES and VS of \tc's values by at most 1.1 log points, and for the maximum \tc's order is better at short contexts (earlier sampler). On fps-bench with the final sampler (bottom), each order is better on its own values: PathFM's order on fresh draws from the backbone's marginals lowers FPS by 0.005--0.011, and \tc's order on PathFM's values lowers it by 0.017--0.020. About half of the latter is an artifact of substituting ranks between finite ensembles: PathFM's values ordered by an independent PathFM seed lose 0.008 [0.004, 0.011].

\paragraph{PathFM seeds.} On fps-bench, PathFM-300M seeds 0 and 1 differ by 0.002 FPS on 88 common tasks, while seed 2 fails on three short yearly tasks and scores 0.017--0.019 lower; \tc{} with TimesFM-3 stays ahead of every seed (by 0.014 [0.003, 0.027] against the best).

\section{Training-corpus tests}\label{app:leak}
\begin{table}[H]
\caption{PathFM's archive lead appears mainly on datasets listed in its training corpus. Computed on the 130 cells (29 sources) of an earlier single-backbone archive run, a subset of the 309-cell archive of Table~\ref{tab:pathfm}. ES of \tc{} (earlier persistence-mixture sampler) against native PathFM-300M in log points, positive favors \tc, 95\% source intervals; single-source entries have no interval. Listed: the seven sources named in the corpora of both PathFM and Chronos-2; outside: the other 19. Solar has unclear membership; two traffic sources with ambiguous names are left out. (c) 2026 targets before and after the PathFM release (30 October 15:56 UTC) for the same sources; --: no scored cell.}
\label{tab:leak}
\centering\footnotesize
\setlength{\tabcolsep}{2.4pt}
\begin{tabular}{@{}lrrr@{}}
\toprule
\multicolumn{4}{@{}l}{\emph{(a) Ensemble ES on archive cells}}\\
Membership & Histories & Cells/src & Log points\\
Seven listed & all & 25/7 & $\mathbf{-19.6}$ \ci{$-26.9$}{$-11.2$}\\
Seven listed & $L\ge511$ & 16/7 & $\mathbf{-24.0}$ \ci{$-32.9$}{$-13.8$}\\
Outside & all & 93/19 & $\mathbf{+2.8}$ \ci{$+1.4$}{$+4.4$}\\
Outside & $L\ge511$ & 55/19 & $+1.2$ \ci{$-0.3$}{$+2.7$}\\
Solar (unclear) & all & 6/1 & $-7.6$\\
Solar (unclear) & $L\ge511$ & 4/1 & $-8.8$\\
Listed $-$ outside & all &  & $\mathbf{-22.4}$ \ci{$-29.8$}{$-14.0$}\\
Listed $-$ outside & $L\ge511$ &  & $\mathbf{-25.3}$ \ci{$-34.3$}{$-14.9$}\\
\midrule
\multicolumn{4}{@{}l}{\emph{(b) Paired single-backbone ES on the same archive indices}}\\
Membership / $L$ & Chronos-2 & Timestral & Timestral $-$ Chronos-2\\
Listed / all & $-16.2$ & $-29.2$ & $\mathbf{-13.0}$ \ci{$-20.2$}{$-4.9$}\\
Listed / $\ge511$ & $-20.4$ & $-33.8$ & $\mathbf{-13.4}$ \ci{$-24.0$}{$-3.3$}\\
Outside / all & $+0.4$ & $+2.4$ & $\mathbf{+2.0}$ \ci{$+0.7$}{$+3.3$}\\
Outside / $\ge511$ & $-0.8$ & $+1.0$ & $\mathbf{+1.7}$ \ci{$+0.6$}{$+2.9$}\\
Solar / all & $-4.1$ & $-14.1$ & $-10.0$\\
Solar / $\ge511$ & $-8.0$ & $-11.8$ & $-3.8$\\
\midrule
\multicolumn{4}{@{}l}{\emph{(c) Historical archive and 2026 counterparts by actual target dates}}\\
Source / $L$ & Archive & 2026 pre & 2026 post\\
Melbourne / 511 & $-34.2$ & $+3.0$ & $+9.7$\\
Melbourne / 2048 & $-41.0$ & -- & $+10.7$\\
AEMO wind / 511 & $-25.5$ & $+3.8$ & $+3.2$\\
AEMO wind / 2048 & $-37.9$ & -- & $+1.1$\\
London air / 511 & $-33.1$ & $+10.3$ & $+12.0$\\
London air / 2048 & $-34.1$ & -- & --\\
NYC taxi / 511 & $-28.1$ & $+5.1$ & --\\
NYC Uber / 511 & $-23.7$ & $+5.2$ & --\\
NYC Uber / 2048 & $-35.4$ & -- & --\\
Seattle / 511 & $-1.4$ & $+0.5$ & $+1.4$\\
Seattle / 2048 & $-7.4$ & $+2.7$ & $+1.4$\\
Seattle / 8096 & -- & $+1.0$ & $-1.0$\\
\bottomrule
\end{tabular}
\end{table}

Table~\ref{tab:leak} gives three observational checks. (a) On archive datasets in the training corpus of both PathFM and Chronos-2 (electricity, wind farms, pedestrian counts, taxi, Uber, KDD Cup 2018, M4) PathFM is ahead by 20 log points in ES over all history lengths and by 24 at $L\ge511$; on the other 19 sources \tc{} is ahead by 2.8 over all lengths, and the two are level at $L\ge511$ (+1.2 [$-0.3$, 2.7]). Solar, whose membership is unclear, and two traffic sources listed under ambiguous names are kept apart. (b) On the in-corpus datasets Timestral, which does not list them, is 13 log points further behind PathFM than Chronos-2, which does; elsewhere it is 2 log points ahead. (c) On post-release data from the same sensors PathFM's advantage disappears at long contexts: for Melbourne pedestrians, a PathFM lead of 34--41 log points in the archive turns into an \tc{} lead of 10--11, unlike a control source outside the corpus; at $L=96$ PathFM stays ahead on post-release mobility counts. The sources of (c) were chosen because their archive cells showed large PathFM leads, and a change of period alone also moves the comparison (2.3 log points between October and November on the post-release panel, against 35--50 here). Corpus membership is known per dataset, not per window, and Timestral's list is incomplete.

\section{Further failure analyses}\label{app:fail}
\paragraph{Cross-channel dependence.} On the 32 multivariate fps-bench tasks, shuffling PathFM's paths across channels worsens a cross-channel variogram score by 2.9\% [1.0, 5.2]; \tc, which samples channels independently, is 7.2\% [0.2, 16.8] worse on that score. Asking the model about pairwise differences of standardized channels gives a correlation matrix that improves the score by 1.8\%, no better than the historical correlation (1.5\%).

\paragraph{Volatility clustering.} On 40 crypto assets after the cutoff, a GARCH(1,1) model with Student innovations fitted to each window's returns is better than \tc{} by 5--6\% in ES at $L=96$ and by 2\% at $L=511$, and tied at longer contexts.

\paragraph{Asking more than twice.} Querying $x_t\pm x_{t-k}$ gives the forecast variances $v_\pm$ of $Y_h\pm Y_{h-k}$, and $\Cov(Y_h,Y_{h-k})=(v_+-v_-)/4$, so in principle further queries identify the far dependence that Proposition~\ref{prop:nonid} leaves free. Frozen models answer such queries incoherently: the forecast variance of a horizon sum exceeds the largest variance attainable by any coupling of the step marginals in 51 of 92 river windows for TimesFM-3 and 72 of 92 for Chronos-2. A third query on lag-2 differences, used to fix lag-2 correlations in the maximum-entropy Gaussian, changes FPS by $-0.0006$ [$-0.0036$, $+0.0016$] on Chronos-2. Taking the far dependence from history instead, with the leading principal components of past $H$-step error paths, is neutral on fps-bench and improves the CRPS of the maximum by 4--6\% on long GIFT-Eval horizons; the modes alone lose 0.011--0.014 FPS.

\section{Cost}\label{app:cost}
\begin{table}[H]
\caption{Inference cost on identical inputs (Quadro RTX 4000, batch 16, 32 iid paths, three timed repetitions). The timing sample (fps-bench row) is the first window of each task with at most 16 series and context 96, so its FPS is not comparable with Table~\ref{tab:fps}; panels 1 and 2 are two earlier collections of open measurement series, used here only for timing.}
\label{tab:cost}
\centering\small
\begin{tabular}{@{}llrrrr@{}}
\toprule
Cohort & Method & FPS & Sum skill & ms/window & peak MiB\\
\midrule
\csname @@input\endcsname cost_rows.tex
\bottomrule
\end{tabular}
\end{table}
The ensemble runs Chronos-2 and Timestral-209M on levels and differences, four queries per origin. Table~\ref{tab:cost} and the autoregressive rollout of Appendix~\ref{app:extra} use the earlier persistence-mixture sampler. The rollout was timed on the same GPU and windows (one Chronos-2 call per step for all 32 paths of a series).

\section{Reproducibility}
We plan to release the implementation and experimental scripts in a future revision.
\end{document}